%% file: manuscript.tex
\documentclass[letterpaper,twocolumn,10pt]{article}
\usepackage{usenix2019_v3}
\usepackage{amsmath,amsfonts,amssymb,amsthm}
\usepackage{graphicx,booktabs,multirow,tabularx,tabularray}
\usepackage{algorithm,algorithmic,subfigure,listings}
\usepackage{tikz,pgfplots}
\usetikzlibrary{arrows.meta,positioning,fit}
\pgfplotsset{compat=1.18}
\usepgfplotslibrary{groupplots}
\usepackage{url}
\graphicspath{{Figures/}}
\newcommand{\Description}[1]{}

\usepackage{hyperref}
\hypersetup{hidelinks}
\begin{document}
\raggedbottom
\date{}
\title{\Large\bf Availability-Adaptive Scheduling for Collaborative Edge Domain Adaptation under Intermittent Participation}
\author{%
  {\rm Stefan Behfar}\\
  {\rm Department of Computer Science and Technology, University of Cambridge, Cambridge, UK}\\
  {\rm skb67@cam.ac.uk}
}
\maketitle
\begin{abstract}
Language models at the edge must learn new knowledge, such as a bank's internal code, that appears in some branches at different times. We study three problems that block this learning. (1) Knowledge exists only in local records: public-prior methods such as CrossLM transfer public knowledge and cannot learn an arbitrary new code; (2) a client contributes only if it is online, holds current records and is selected, and in our trace only about a third of online clients hold records from the current round; (3) a code is held by many clients over its lifetime, but the holders are often offline or without records when the code is needed, so redundancy does not guarantee timely exposure. We propose Availability-Adaptive Scheduling (AAS), which ranks online clients by availability, persona, recency and semantic utility. On a  financial workload in which new internal codes are introduced at intervals, we find that: (1) a shared model learns the codes, while a public-prior model does not: with 100 clients, an all-client oracle raises code accuracy from 5\% (chance) to 77.5–95\%, although three of 20 codes are never learned; with 35 clients, all trained policies reach 90--100\% against 20\% (chance) for a CrossLM-style public-prior student; (2) with 0, 30 or 60\% of 100 clients offline, AAS is ahead of other baselines in code accuracy; and it detects more pairs compared to baselines: Random, Top availability,
Oort, FedGS, F3AST, REFL; (3) scheduling costs a median 2.31\% of training time at 35 clients and 3.51\% at 100 clients, which is small for our pool size. \end{abstract}

\section{Introduction}
Language models deployed at the edge must learn knowledge that originates on clients. A bank's internal risk function, for example, may introduce new internal codes or operational-resilience categories at individual branches, and a shared model must learn what these new codes mean. Cloud--edge approaches such as CROSSLM, FDKT, FedCoLLM and FedProxy transfer or co-train language-model knowledge~\cite{crosslm2023,fdkt2024,fedcollm2024,fedproxy2026}, and parameter-efficient methods reduce the cost of adaptation~\cite{lora,adapter,prefix,bitfit}. Yet neither a larger teacher nor a smaller update can reveal an arbitrary knowledge (e.g. internal code) that is absent from the data it receives. The meaning an institution assigns to a new internal code exists only in the records of the branches that hold it, so a public-prior method cannot learn it, while a shared model trained on those records can.

Prior work approaches client selection in three ways. The standard approach samples clients uniformly at random each round. Utility-guided methods such as Oort rank clients by statistical utility (training loss) and system speed to reach a target accuracy sooner~\cite{Oort}. Availability-aware methods model when clients can participate: FedGS builds a data-distribution graph to sample clients fairly under arbitrary availability~\cite{FedGS}, CA-Fed adapts aggregation to correlated client availability~\cite{CA-Fed}, and F3AST learns client participation rates under intermittent availability~\cite{F3AST}. These methods aim to speed convergence or to remove bias from unequal participation on a fixed learning task. Federated continual learning (FCL), such as FedWeIT~\cite{fedweit}, and model editing, such as ROME and MEND~\cite{rome,mend}, address a different problem: they assume the new knowledge is available to training and ask how to learn it without forgetting what the model already knows. \textbf{However, when a new knowledge first appears on a few clients, the coordinator must deliver enough exposure of it to training,
spending a limited per-round budget on the few holders that are online and hold current records, before they become unreachable.} We study Availability-Adaptive Scheduling (AAS), which ranks clients that are online and hold current data by availability, recency, persona and semantic utility. AAS decides whom to select; it could be combined with FCL on the selected updates, and we do not study forgetting. The banking scenario is illustrative only. We use no data from any real financial institution, and all raw records are generated with a FinGPT-adapted language model~\cite{fingpt2023}.

We organize the evaluation around five research questions. \textbf{RQ1 (opportunity):} how much do availability and current-round data eligibility limit exposure to new knowledge? \textbf{RQ2 (learnability):} can internal code-label mappings be learned when every client participates, and how does the repetition factor $q$ matter? \textbf{RQ3 (scheduling):} under a client budget, does AAS improve acquisition or reduce the required $q$ relative to Random, Top availability and all other baseline methods? \textbf{RQ4 (validity and robustness):} do accuracy and likelihood gains reflect learned mappings, and are they consistent against controls and weight changes? \textbf{RQ5 (cost):} what does AAS add in training, payload and scheduler cost?

Our contributions are: (i) A measurement of the learning opportunity (\S\ref{s:problem}). Only about a third of online client-rounds hold current-round data, so data eligibility, not connectivity alone, limits what a scheduler can select. (ii) AAS, an eligibility-first selection rule (\S\ref{ssec:aas}); we specify its scoring terms, their provenance and the full training path. (iii) An evaluation that separates learnability from access (\S\ref{sec:q-oracle}, \S\ref{sec:scheduling-evidence}). An all-client oracle at 100 clients learns arbitrary private mappings (code accuracy 5\% to 77.5–95\%), and at 35 clients a shared model trained on client data reaches 100\% code accuracy against 20\% for a public-prior student. Under a budget of $K=3$ clients per round, AAS newly detects 21.6--24.6 of 32 code/task pairs per availability trace against 10.5 for the All-available sampler, and more than Random in all seven traces. (iv) Measured systems cost (\S\ref{sec:overhead}): Scheduling takes a median 2.31\% of training time at 35 clients and 3.51\% at 100.

\section{The Problem}
\label{s:problem}

Edge adaptation must acquire knowledge the central model lacks, but only through clients that happen to be reachable when it appears.

\subsection{New Knowledge Must Reach Training}
Cloud--edge methods transfer or jointly adapt model knowledge~\cite{crosslm2023,fedcollm2024,fdkt2024,fedproxy2026}, but the knowledge they move comes from public data and existing models. They cannot infer an arbitrary internal code without observing it: understanding financial language does not reveal the meaning an institution has newly assigned to a code such as \texttt{ZENTRA-42}. Only clients whose local records contain the code can supply it. A shared model trained on those records can therefore learn mappings that a public-prior method cannot (public-prior reference in \S\ref{s:evaluation}). This benefit exists only if client data actually reach training.

\subsection{Availability Restricts Learning Opportunities}
A client can influence the shared model in a round only if it is online, holds records from that round, and is selected by the coordinator. Being online is therefore not enough: in our trace, only about a third of the online clients in a round also hold records from that round (Figures~\ref{fig:available_clients_per_round},~\ref{fig:availability_heatmap}), so the scheduler chooses from a pool much smaller than the set of connected clients. Records that carry new internal codes are affected in the same way: many sit on clients that are offline before selection and cannot be reached at all.

\subsection{Redundancy Does Not Ensure Timely Exposure}
\begin{figure*}[t]
  \centering
  \subfigure[Online and eligible clients]{
    \includegraphics[width=0.3\textwidth]{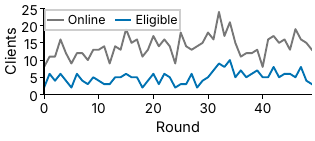}
    \label{fig:available_clients_per_round}}\hfill
  \subfigure[Availability heatmap]{
    \includegraphics[width=0.3\textwidth]{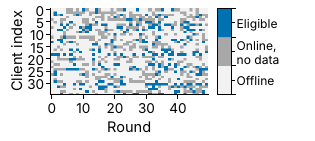}
    \label{fig:availability_heatmap}}\hfill
  \subfigure[Eligible holders per code]{
    \includegraphics[width=0.3\textwidth]{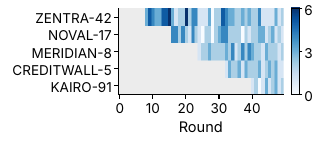}
    \label{fig:available_clients_carrying_each_code}}
  \caption{Availability and exposure opportunity (35-client trace). (a,b) Only some online clients also hold current-round data; neither panel shows scheduler selections. (c) Opportunities to see each code vary over time: gray cells precede the code's appearance, and white cells after it indicate that no eligible client holds it; earlier codes have longer adaptation windows.}
  \label{fig:availability_overview}\label{fig:semantic_drift_setup}
\end{figure*}

An internal code is usually held by many clients over its lifetime, which suggests that it will be seen often. Figure~\ref{fig:available_clients_carrying_each_code} shows that this does not follow. Holders may be offline or without records in individual rounds, and a code that appears late has fewer records and fewer rounds in which to be learned than an earlier one. Redundancy over a code's lifetime therefore does not guarantee exposure when the code is needed, and the scheduler must decide in each round which of the few reachable holders to use. Our observations in (\S\ref{s:evaluation}) give the effects of availability and data volume.

\section{Federated Adaptation and Scheduling}
\label{s:method}
The architecture has a central coordinator for selection and aggregation, with local training data assigned to clients. It is centrally coordinated federated adaptation.

\subsection{Local Training and Aggregation}
\label{ssec:local-training}
The client is adapted by local causal-language-model training and federated averaging of LoRA parameters. LoRA freezes pretrained weights and trains low-rank parameter updates~\cite{lora}; aggregation follows the sample-weighted model-averaging principle of FedAvg~\cite{mcmahan2017communication}, restricted here to the trainable adapter coordinates.
At round $t$, every selected client $i\in S_t$ receives a deep copy of the shared model, trains it for one local epoch with the base model frozen, and returns its adapter. Local training uses \texttt{distilgpt2} (81.9M parameters) with AdamW, learning rate $5\times10^{-5}$, and a 256-token maximum sequence length, see appendix~\ref{app:setup-details} for more detail. The 35-client LoRA studies freeze the base model and train rank-8 adapters (scale 16, dropout 0.05) on the attention projection for one local epoch; the 100-client full fine-tuning studies train all weights for ten local epochs. None of these settings is varied in this paper, and none is a scheduler coefficient.

Let $D_i^t$ denote the current-round rows held by client $i$ and $D_{i,\mathrm{drift}}^t\subseteq D_i^t$ its drift-tagged subset (rows with a nonempty internal code). The implementation increases the frequency of drift evidence by duplication, not by multiplying a per-example loss:
\begin{equation}
\widetilde D_i^t=D_i^t\uplus(q-1)D_{i,\mathrm{drift}}^t,
\qquad N_{i,t}^{\mathrm{eff}}=|\widetilde D_i^t|.
\label{eq:effective-local-data}
\end{equation}
Here $\uplus$ is multiset union and $q=8$ is a manually selected oversampling factor, so a drift row appears eight times and an ordinary row once. This is a data-weighting choice intended to strengthen sparse drift evidence, not a theorem about the number of examples needed for acquisition. Because aggregation also uses the effective row count, oversampling changes both local optimization and the relative weight of a client's returned update.

The training objective is the usual autoregressive negative log-likelihood,
\begin{equation}
\mathcal L_i^t(\theta)=-\sum_{x\in\widetilde D_i^t}
\sum_{j=2}^{|x|}\log p_\theta(x_j\mid x_{<j}),
\label{eq:local-loss}
\end{equation}
which follows from factorizing the sequence probability into next-token conditionals. Equation~\ref{eq:local-loss} specifies the intended prediction target, not a scheduler utility. In the executable, padding positions are not masked out of the labels; because the padding token is GPT-2's end-of-sequence token, the numerical loss also includes padded end-of-sequence targets. The LoRA experiments retain this behavior, and we interpret them accordingly. One local epoch with batch size $b$ gives $\lceil N_{i,t}^{\mathrm{eff}}/b\rceil$ optimizer steps.

\subsection{AAS Policy: Provenance and Interpretation of the Scoring Rules}
\label{ssec:aas}
AAS ranks online clients that hold current-round data. Section~\ref{s:problem} shows why a rule is needed: only 2--10 of the 8--24 online clients hold current-round data, and an internal code is learned only if a selected client's data carry it. With $K$ selections per round, the scheduler must (N1) choose only among online clients with current-round data, (N2) direct selections to personas, internal codes that earlier rounds trained on rarely, (N3) favor updates whose data carry code evidence, and (N4) avoid relying on one persona round after round. We know of no published rule that meets these needs together, so AAS combines principles from utility-aware and participation-balanced selection~\cite{Oort,FedGS,F3AST} and count-based prioritization~\cite{bellemare2016unifying}. The functions and constants are AAS design choices. As in Oort~\cite{Oort}, which treats its straggler exponent $\alpha$ as a stated default, each constant here is a design default whose sensitivity we report (\S\ref{sec:weight-replay}). 

\paragraph{Recency and persona representation (N2, N4).}
A persona that has already received many selected updates adds less new coverage, so we score representation by a reciprocal of its count, and add a recency signal from \texttt{last\_seen} counter $\ell_i$:
\begin{equation}
F_i(t)=\frac{1}{1+\ell_i(t)},\qquad
B_i(t)=\frac{1}{1+n_{g(i)}(t)},
\label{eq:freshness-balance}
\end{equation}
where $n_{g(i)}$ counts earlier selected updates of client $i$'s persona. The form is the count-based prioritization of~\cite{bellemare2016unifying,FedGS,F3AST}; it is bounded by one, finite at zero and has no constant. $F_i$ favors recently selected clients; a recently selected client is likely still online and holds fresh data.

\paragraph{Code evidence (N3).}
Updates without code evidence cannot teach a mapping, and longer notes carry more text, so we score
\begin{equation}
T_i(t)=\min\left\{1,\frac{\operatorname{mean}_{x\in D_i^t}|x|_{\mathrm{char}}}{200}\right\},\qquad P_i(t)\in\{0,\,0.45,\,0.80\}
\label{eq:text-richness}
\end{equation}
for no active code, an active code, and a code introduced this round. Both are AAS proxies, not probabilities: $200$ characters sets the length at which $T_i$ saturates, and $0.45/0.80$ order the three cases with a new code scored highest.

\paragraph{Rarity and persona--region need (N2).}
Internal codes that earlier rounds trained on rarely should receive selection priority. Let $c_z(t)$, $n_{g}(t)$ and $n_{r}(t)$ count earlier selected occurrences of internal code $z$, persona $g$ and region $r$. We define
\begin{align}
E_i(t)&=\frac{1}{|Z_i^t|}\sum_{z\in Z_i^t}\frac{1}{1+c_z(t)},\label{eq:exposure}\\
G_i(t)&=0.6\,\frac{1}{1+n_{g(i)}(t)}+0.4\,\frac{1}{1+n_{r(i)}(t)},\label{eq:persona-region}
\end{align}
with $E_i=0$ when the client has no active code. The reciprocal $1/(1+n)$ follows count-based exploration~\cite{bellemare2016unifying}: each additional occurrence lowers priority. The persona--region split $0.6/0.4$ is a design choice, varied in Figure~\ref{fig:measured-parameters}.

\paragraph{Combined score (N1--N4).}
We combine the signals in a weighted sum and multiply it by the availability probability $p_i^t\in[0,1]$. The multiplicative form follows Oort~\cite{Oort}, which multiplies a client's statistical utility by a system-utility factor:
\begin{align}
U_i(t)&=0.20\,T_i+0.30\,P_i+0.35\,E_i+0.15\,G_i,\label{eq:semantic-score}\\
C_i(t)&=0.10\,\mathbf 1\{n_{g(i)}(t)>0\},\label{eq:penalty}\\
R_i(t)&=p_i^t\left[0.35\,F_i+0.25\,B_i+0.40\,U_i\right]-C_i.
\label{eq:aas-score}
\end{align}
Within $U_i$, code rarity $E_i$ has the largest share ($0.35$) because a client matters most when it holds codes that earlier rounds trained on rarely. Code activity $P_i$ follows ($0.30$), since without a code there is nothing new to learn, then text richness $T_i$ ($0.20$) and persona--region need $G_i$ ($0.15$). In $R_i$, utility is weighted first ($0.40$), then recency ($0.35$) and persona representation ($0.25$). The weights inside each bracket sum to one, so the gated sum lies in $[0,1]$ and $R_i\in[-0.10,1]$. $C_i$ is a prior-representation penalty against reusing a persona (N4); the executable calls it a correlation penalty, but it estimates no correlation. All weights are design defaults, not derived. The inner weights of $U_i$ change perplexity by less than the seed spread (Figure~\ref{fig:sensitivity}), and the penalty $0.10$ is varied in Figure~\ref{fig:measured-parameters} (\S\ref{sec:weight-replay}). Scores are computed once from the preselection state, and a stable descending sort returns at most $K$ clients (Algorithm~\ref{alg:aas}).

\begin{algorithm}[t]
\footnotesize
\caption{Federated learning with the implemented AAS scheduler}
\label{alg:aas}
\begin{algorithmic}[1]
\STATE \textbf{Input:} shared LoRA model $\theta_t$, round data $D^t$,
availability indicators $a_i^t$, probabilities $p_i^t$, and budget $K=3$
\STATE \textbf{State:} recency counters $\ell_i$; persona/region counts
$n_g,n_r$; internal code exposures $c_z,e_k$
\STATE $\mathcal A_t\gets\{i:a_i^t=1\ \land\ D_i^t\neq\varnothing\}$
\FOR{$i\in\mathcal A_t$}
  \STATE compute $F_i,B_i$ (Eq.~\ref{eq:freshness-balance}); $T_i,P_i,G_i,E_i$ and $U_i$ (Eq.~\ref{eq:semantic-score}); $C_i$ and $R_i$ (Eq.~\ref{eq:aas-score})
\ENDFOR
\STATE $S_t\gets\operatorname{Top}_{\min(K,|\mathcal A_t|)}
\{R_i:i\in\mathcal A_t\}$ using descending stable sort
\FOR{$i\in S_t$}
  \STATE Copy $\theta_t$ and train one local epoch with AdamW on
  $\widetilde D_i^t=D_i^t\uplus(q{-}1)D_{i,\mathrm{drift}}^t$; return
  $(\theta_{i,t}^{\mathrm{LoRA}},N_{i,t}^{\mathrm{eff}})$
\ENDFOR
\STATE Average returned LoRA tensors using weights
$N_{i,t}^{\mathrm{eff}}/\sum_{j\in S_t}N_{j,t}^{\mathrm{eff}}$;
if no update returns, retain $\theta_t$
\STATE If $S_t\neq\varnothing$, update $n_g,n_r,c_z,e_k$ from selected rows,
reset selected $\ell_i\gets0$, then increment every counter
$\ell_i\gets\ell_i+1$
\end{algorithmic}
\end{algorithm}

\subsection{Comparison Policies}
As baselines for our study, we use \textbf{Random} which samples uniformly without replacement from eligible clients, up to the selection budget $K$; it selects all candidates when fewer than $K$ exist. \textbf{No-persona} retains AAS's availability, freshness, and non-group semantic ranking but zeros persona underrepresentation, subtracts the persona/region-need contribution, and removes the group penalty. Removed weights are not redistributed and persona assignments remain unchanged.

Two references ignore availability. \textbf{All-available} samples $K$ clients uniformly from all registered clients, whether online or not; a selected client without current-round records produces no update. It shows what the same budget achieves without availability information. The \emph{all-client oracle} (§5) instead trains every client that holds
current-round records, ignoring both online status and the budget. It bounds what full access achieves and is not an equal-budget comparison.

The \emph{public-prior student} $M_X$ is DistilGPT-2 fine-tuned centrally on the 1,080 deduplicated background texts of the workload: every source record with its private code-lookup suffix removed. It therefore sees the same
financial context as the clients but none of the internal code mappings, the information that a public-prior method such as CrossLM~\cite{crosslm2023} also lacks. Every other policy starts from this checkpoint, so any gain
over $M_X$ comes from mappings delivered by client updates. 

\subsection{Internal Code Evaluation}
\label{ssec:internal-code-evaluation}
The baseline experiment uses three sentiment-label candidates given in \S\ref{sec:accuracy-audit}. 
For each active internal code $c_z$, the evaluator scores two tasks by completion NLL, $\mathrm{NLL}(\ell\mid\pi)=-\log p_\theta(\ell\mid\pi)$. In the code task, the prompt $\pi_z^{\mathrm{code}}=$ ``$z$ Answer code:'' is completed by one of the arbitrary answer codes (in our study \texttt{ALPHA}, \texttt{BRAVO}, \texttt{CHARLIE}, \texttt{DELTA} or \texttt{ECHO}). In the sentiment task, the prompt $\pi_z^{\mathrm{sent}}=$ ``$z$ signal label:'' is completed by \texttt{positive}, \texttt{neutral} or \texttt{negative}. The prediction is $\hat y_z=\arg\min_\ell\mathrm{NLL}(\ell\mid\pi_z)$ over that task's candidates, and accuracy is the fraction of active codes with $\hat y_z=y_z$. Macro-code accuracy gives each code equal weight, and sample-weighted accuracy weights each code by its number of evaluation samples. The margin
\begin{equation}
\mathrm{margin}_k=\min_{\ell\ne y_k}\mathrm{NLL}(\ell\mid\pi_k)-\mathrm{NLL}(y_k\mid\pi_k)
\label{eq:margin}
\end{equation}
is positive when the correct answer is preferred over the best wrong answer. Each internal code is tested on two tasks, and each task has two probes: held-out prompts worded differently from the training data. After every round we score each probe by comparing the NLL of the correct answer with that of every wrong candidate, and the margin is the NLL of the best wrong candidate minus the NLL of the correct answer. A positive margin means the model prefers the correct answer. A code/task pair counts as \emph{newly detected} if, in each of rounds 47--49, both probes are answered correctly and the mean margin of the two probes is at least 0.05. Requiring three consecutive rounds avoids counting a lucky round, and the 0.05 threshold avoids counting a correct answer that wins by a negligible gap.  

\section{Experimental Design and Metrics}
\label{s:evaluation}\label{sec:measured-evidence}\label{sec:new-analysis}
\subsection{Workloads and Training}
Financial notes are generated using \texttt{meta-llama/Meta-Llama-3-8B} with the FinGPT adapter~\cite{yang2023fingpt}; the federated model is \texttt{distilgpt2}. The workload is synthetic: 1,080 notes on ETFs, rates, earnings, regulation, central banks, and small-cap outlooks are spread over 35 clients, seven personas, and 50 rounds. The notes supply the background language distribution, and appended code-to-label mappings, which activate on prescribed rounds, supply the controlled test of what participating clients teach the model. Keyword matching assigns records to personas and corresponding clients; unmatched records receive a random persona. Appendix~\ref{app:setup-details} gives the workload construction, evaluation procedure, complete configuration, and validation. 

Availability is derived from the device traces of~\cite{yang2021characterizing}. We treat a device as available to train while it is connected to Wi-Fi (from its network events). We fold the observed days (a median of five per device) onto one 24-hour day divided into the 50 rounds, and set a device's availability probability in a round to the fraction of that time slot it was on Wi-Fi, averaged over its observed days. The traces carry no location, so timezone structure is simulated: each client keeps the timezone group tied to its persona (Appendix~\ref{sec:workload-design}), we assume trace timestamps are device-local, and shift each profile by a fixed clock offset per group (ASIA 0\,h, EU $+6$\,h, US $+13$\,h; GLOBAL unshifted). Availability in each round is then drawn as a Bernoulli sample with this probability.
Online status and training eligibility differ. Let $a_i^t\in\{0,1\}$ be the availability indicator and $d_i^t=\mathbf 1\{|D_i^t|>0\}$ indicate at least one workload row for client $i$ in round $t$. The online and eligible sets are
\begin{equation}
\mathcal O_t=\{i:a_i^t=1\},\qquad
\mathcal A_t=\{i:a_i^t=1\ \land\ d_i^t=1\}.
\label{eq:online-eligible-sets}
\end{equation}

Predictions and margins follow §\ref{ssec:internal-code-evaluation}: each probe predicts
the candidate with minimum completion NLL, and the margin is
Eq.~\eqref{eq:margin}. An internal code-label mapping has the form:
\begin{quote}\small\ttfamily
Code: ZENTRA-42\\
Answer code: ALPHA\\
Signal label: positive\\
Meaning: regional bank liquidity stress is improving
\end{quote}
Each code is tested on two tasks. In the \emph{code task}, the prompt
asks for the answer code (e.g., ``Code: ZENTRA-42 / Answer code:'') and
the correct completion is an arbitrary token such as \texttt{ALPHA}
(\texttt{ALPHA}--\texttt{ECHO} in our study). Nothing in the
code or its meaning predicts the token, so the task is a pure lookup:
chance is one over the number of candidates (20\% with five answer codes),
and accuracy above chance means the mapping was learned. In the
\emph{sentiment task}, the prompt asks for the signal label (e.g.,
``ZENTRA-42 signal label:'') and the completion is positive, neutral or
negative. Chance is 33\%, and a class prior can raise it further, so
sentiment accuracy alone does not show that the code was learned. The
code-removal control (§\ref{ssec:explicit35}) tests this: replacing the code
with \texttt{UNKNOWN} lowers sentiment accuracy from 100\% to 40\%.

\subsection{Study Alignment}
Table~\ref{tab:rq-map} lists the research questions (RQs), the experiments, the results, and how each answers the RQ. The 100-client policy study trains and evaluates 20 internal codes and does not test a 35-client-trained model on 100 clients; within a control/seed pair policies share initialization and evaluation rows, whereas across seeds workload and initialization change together. Population, task and workload change together between studies, so 35 versus 100 clients is an execution comparison. Inner runs use an NVIDIA GB10, four Torch threads, Torch 2.14.0, Transformers 5.17.0 and PEFT 0.21.0; the student has 81.9M parameters and local training follows \S\ref{ssec:local-training}.

\begin{table*}[t]
\centering\small
\setlength{\tabcolsep}{4pt}
\caption{What was run, what was found, and what it answers.}
\footnotesize
\label{tab:rq-map}
\begin{tabular}{@{}p{0.045\textwidth}p{0.30\textwidth}p{0.35\textwidth}p{0.24\textwidth}@{}}
\toprule
RQ & Experiment & Main result & Conclusion\\
\midrule
1 & Availability trace of 35 clients over 50 rounds, no training (\S\ref{s:evaluation}) & Only about a third of online client-rounds also hold current-round data, and code holders are often absent & \textbf{Yes: data eligibility limits exposure, so a scheduler choose among eligible.}\\
\addlinespace
2 & All-client oracle, 100 clients: every client with data trains, repetition factor $q=1$--$8$ (\S\ref{sec:q-oracle}) & Code accuracy rises from 5\% to 77.5--95\%; three codes are never learned at any $q$ & \textbf{Yes: most mappings are learnable when all clients train, which sets the ceiling for scheduling.}\\
\addlinespace
3 & Matched scheduling, 100 clients, budgets $K=2,3,5,10$: AAS, Random, Top availability, Oort, FedGS, F3AST, REFL and budgeted All-available; $q=1$--$8$, seven traces (\S\ref{ssec:stage2}) & AAS detects more pairs than every baseline in the mean at each $K$ (+0.3--4.5 of 32) and reaches 70\% of pairs sustained at $q=4,2,2,2$ (Random: not by $q=8$ at $K=2,3$). At $K=3$ code accuracy is 0.80 and 0.81 against 0.75 and 0.71 for the best other policy at $T=0,0.3$, and level at $T=0.6$. All-available executes only 15--18\% of its budget. & \textbf{Yes, at small budgets: AAS detects more pairs and needs a smaller $q$; at $K=10$ and 1–15 eligible per round, most rounds have no competition, so every policy picks the same set (That explains why AAS $\approx$ Random).}\\
\addlinespace
3 & Ablation: Explicit-supervision study, 35 clients, three policies (\S\ref{ssec:explicit35}) & Of the 7 code/task pairs the public-prior student fails, AAS acquires all 7; Random and Top availability acquire 6 and miss KAIRO-91, the latest code & \textbf{Yes: AAS acquires the latest code that the other two policies miss.}\\
\addlinespace
3, 4 & Ablation: 35 clients, eight seeds: AAS, No-persona, Random, Top availability, All-avail.\ (\S\ref{ssec:explicit35}, Fig.~\ref{fig:explicit35-all}d--f) & AAS has the lowest mean loss and differs significantly from All-avail.\ (lower in 7 of 8 seeds; exact paired sign-flip $p=0.023$, smallest attainable $0.008$).  & \textbf{Yes: AAS is lower than all four baselines in most of the rounds.}\\
\addlinespace
4 & Robustness: 177 coefficient settings (35 clients); six workload controls $\times$ four policies (24 runs, 35 clients); three controls $\times$ four policies $\times$ three seeds (36 runs, 100 clients) (\S\ref{sec:weight-replay}, \S\ref{sec:validation}) & Changing the weights shifts loss by less than the seed-to-seed spread. In the six 35-client controls AAS has lower loss than No-persona in 4 and higher in 2, by at most 0.027 NLL. & \textbf{Yes: the results do not depend on tuned weights; the persona terms add no consistent loss gain.}\\
\addlinespace
5 & Cost accounting: training, adapter payload, scheduler latency and a coordinator benchmark with up to 1,000 candidates (\S\ref{sec:overhead}) & Scheduling takes a median 2.31\% of training time at 35 clients and 3.51\% at 100. Coordinator latency grows about linearly with the number of candidates. & \textbf{Yes: selection is cheap at the pool sizes we ran, but its cost grows with the number of candidates.}\\
\bottomrule
\end{tabular}
\end{table*}

\section{Oracle Learnability Before Scheduling}
\label{sec:q-oracle}
The first question is whether private supervision can teach the public-prior student a new internal mapping even when participation is unrestricted. Only after this check can a scheduling experiment distinguish an information-access problem from a learning failure. Later sections report policy, weight, persona and system-cost measurements under their own protocols.

\subsection{Public-Prior Student, Oracle, and Two Prediction Tasks}
The \emph{public-prior student} $M_X$ is DistilGPT-2 adapted on 1,080 public background texts without private lookup suffixes  (It has seen no internal codes). It is our CrossLM-style public-prior reference and the starting point of every policy in this section. Private training converts 972 source records into 1,944 supervised examples, with two tasks per record: the code task asks for an internal code given its meaning, and the sentiment task asks for the sentiment given the code. Client placement and introduction times are preserved. The study has 100 registered clients, 20 internal codes and 50 rounds. The \emph{oracle} treats every client as online and trains every client that holds current-round data, without a selection budget. It cannot train a client that has no current-round private records.

Each repetition factor $q\in\{1,\ldots,8\}$ is an independent retraining from the identical saved $M_X$ checkpoint, not a continuation of the previous $q$. The sweep uses full fine-tuning of 81,912,576 parameters on CUDA, ten public epochs, ten local epochs, learning rate $5\times10^{-5}$ and maximum sequence length 256. Private loss scores target completions only, masking prompts and padding. Here $q$ is the local repetition factor applied to private training examples; it is neither the number of selected clients nor a cumulative presentation count. Increasing $q$ increases work per selected example while other training settings remain fixed.
Evaluation uses 80 controlled synthetic probes: two per internal code for each of two tasks. 

\subsection{What Counts as Detection?}
\begin{figure*}[t]
\centering
\begin{minipage}[c]{0.48\textwidth}
  \centering
  \includegraphics[width=\linewidth]{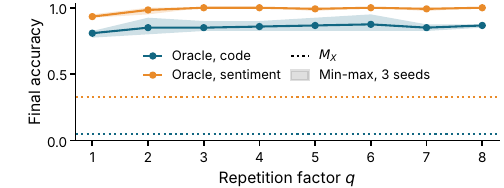}\\[-2pt]
  {\small(a) Accuracy versus $q$}
\end{minipage}\hfill
\begin{minipage}[c]{0.48\textwidth}
  \centering
  \includegraphics[width=\linewidth]{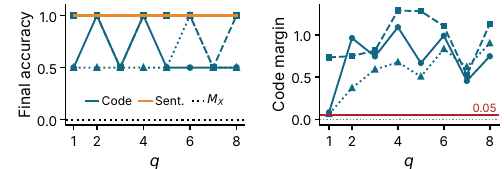}\\[-2pt]
  {\small(b) ZENTRA-42}
\end{minipage}
\caption{All-client oracle versus the same public-prior student $M_X$ (100 clients, training seeds 42--44; every data-bearing client trains; horizontal axes are independently retrained repetition factors $q$ with local epochs fixed; full-fine-tuning results, separate from the LoRA measurements). (a) Final accuracy: seed means, min--max bands, dotted $M_X$ (code 5\%; sentiment 35\%, 35\%, 27.5\%). (b) ZENTRA-42: code accuracy per seed (circle, square, triangle: seeds 42, 43, 44), sentiment (same in all seeds), and the code task's mean correct-versus-best-decoy NLL margin (Eq.~\ref{eq:margin}; red line: the 0.05 gate). Code is newly detected only at some $q$, which differ by seed; sentiment is initially correct and retained. A positive mean margin alone does not imply both probes are correct.}
\label{fig:q-oracle-all}
\end{figure*}

For each internal code/task pair (code and sentiment prediction), sustained final detection requires both probes correct and mean correct-versus-best-decoy NLL margin at least 0.05 in each of rounds 47--49. An initially correct task is reported separately; its later correctness is retention rather than newly acquired knowledge. 
The smallest successful tested integer is
\begin{equation}
 q^{\star}_{k,u}=\min\{q\in\{1,\ldots,8\}:D_{k,u}(q)=1\},
 \label{eq:q-tested-threshold}
\end{equation}
where $u$ is the code or sentiment task and $D_{k,u}$ denotes the final sustained criterion. If no tested $q$ succeeds, the result is ``not detected in $q=1\ldots8$,'' rather than an extrapolated threshold. Initially correct tasks have no new-acquisition threshold. This is a minimum over tested settings, not a claim that every larger $q$ succeeds. The whole-workload readiness test additionally requires all internal code/task pairs sustained, improved code accuracy over $M_X$, and sentiment accuracy above a code-removal control. 
Figure~\ref{fig:q-oracle-all}a shows a substantial improvement over $M_X$: public code accuracy is 5\% and sentiment 27.5--35\%; oracle final code accuracy ranges from 77.5\% to 95\% and sentiment from 92.5\% to 100\% (three seeds, $q=1\ldots8$).

\subsection{ZENTRA-42: A Concrete Mapping}
\label{ssec:ZENTRA-42}
Figure~\ref{fig:q-oracle-all}b gives a code-level example. The actual dataset internal code is \texttt{ZENTRA-42}. Its public-prior student code accuracy is zero. Both code probes are correct in the last three rounds at $q=2,4$ (seed 42), $q=1,2,4,5,6,8$ (seed 43) and only $q=6$ (seed 44), so $q^{\star}_{\mathrm{ZENTRA},\mathrm{code}}=2,1,6$. Elsewhere final code accuracy is 50\% and sustained detection fails; a positive average margin does not repair an incorrect probe. This nonmonotonic, seed-dependent pattern shows why a single threshold would be misleading.
ZENTRA-42 sentiment is already correct and stays correct at all tested $q$.

\begin{figure*}[t]
\centering\includegraphics[width=.54\textwidth]{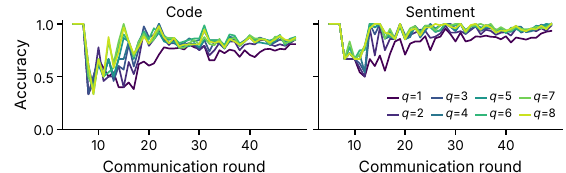}
\caption{Oracle learning trajectories (mean of seeds 42--44) for independently retrained $q$ values. Each round evaluates currently active internal codes, so the probe population changes after introductions. Final detection is assessed separately in Figure~\ref{fig:q-oracle-all}b.}
\label{fig:q-trajectories}
\end{figure*}

\section{Scheduling Benefits}
\label{sec:scheduling-evidence}
\subsection{From Oracle to Budgeted Participation}
\label{ssec:stage2}
With learnability separated from access, the systems question is whether scheduling improves acquisition when only a limited subset of clients can train. In the 100-client design, AAS, uniform Random and Top availability select at most $K$ currently online, data-bearing clients, and we sweep $K\in\{2,3,5,10\}$. Top availability ranks these candidates by availability propensity. We add Oort~\cite{Oort}, FedGS~\cite{FedGS}, F3AST~\cite{F3AST} and REFL~\cite{abdelmoniem2023refl}, using only each method's selection rule on the same eligible set; their system-speed, aggregation and straggler parts are omitted and constants untuned. The budgeted All-available reference instead samples $K$ of the full 100 registered clients, ignores offline fraction rates, and skips selected clients with no current-round rows. 

$T$ is the target mean offline fraction, with target online probability $1-T$ (trace-derived profiles calibrated to mean online probability $1-T$ with a common multiplier); we evaluate $T\in\{0,0.3,0.6\}$. Random is uniform selection among eligible clients after the trace is drawn, so $T$ does not change its ranking rule. Matched availability seeds use shared random draws across $T$, and offline-fraction-obeying policies share each realized trace; heterogeneous traces preserve relative client/time propensities after calibration. At $T=0$ all clients are online, but selection remains budgeted. Each $q\in\{1,\ldots,8\}$ is retrained from the same saved public checkpoint $M_X$ with the same data, objective and local epochs, using three seeds. Uncertainty is reported using min-max bands.
A reduction in repetition requires complete, paired $q=1\ldots8$ sweeps. For a newly acquired task that both policies detect, define
\begin{equation}
 \Delta q_{k,u}=q^{\star}_{k,u,\mathrm{Random}}-q^{\star}_{k,u,\mathrm{AAS}},
\end{equation}
where positive values favor AAS.
 If no tested $q$ succeeds, the result is ``not detected in $q=1\ldots8$,'' rather than an extrapolated threshold. Initially correct tasks have no new-acquisition threshold. This is a minimum over tested settings, not a claim that every larger $q$ succeeds. The whole-workload readiness test additionally requires all internal code/task pairs sustained, improved code accuracy over $M_X$, and sentiment accuracy above a code-removal control. At least one $q$ must pass this test to proceed to the matched 100-client scheduling stage.

\begin{figure*}[t]
\centering\includegraphics[width=0.8\textwidth]{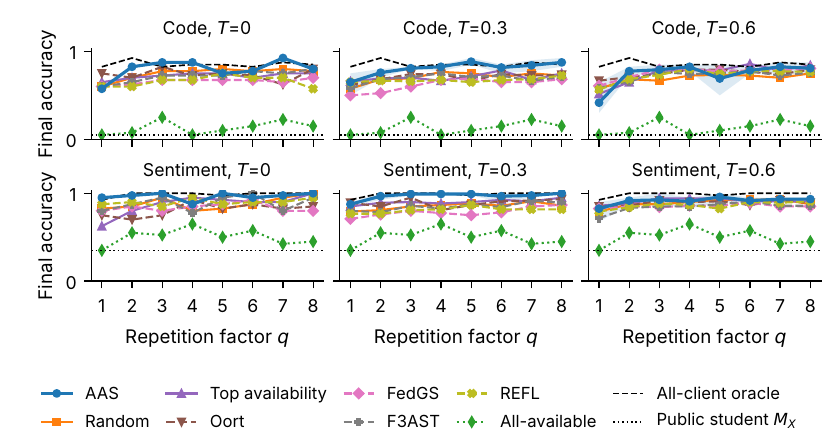}
\caption{Matched 100-client $q$ sweeps at $K=3$ (3 availability traces; other budgets in Figure~\ref{fig:stage2-acq}). Lines are means over the three availability traces and the band is the AAS min--max; at $T=0$ the trace is identical across seeds. Columns are target offline fraction rates $T$; rows are code and sentiment final accuracy. All-available samples three of 100 clients and ignores offline fraction rates, so its curve is the same at every $T$. Dashed lines are the all-client oracle of \S\ref{sec:q-oracle}; dotted lines are the public-prior student $M_X$.}
\label{fig:stage2-sweeps}
\end{figure*}

\begin{figure*}[t]
\centering\includegraphics[width=\textwidth]{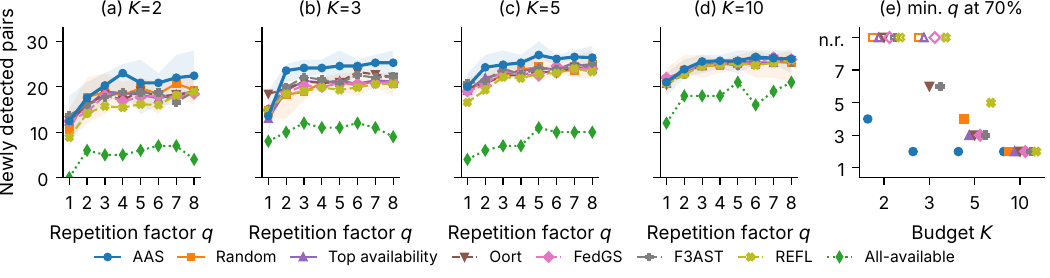}
\caption{Acquisition at 100 clients. (a--d) Newly detected code/task pairs (of 32, initially correct pairs excluded) against $q$ for $K=2,3,5,10$; lines are means over seven traces ($T\in\{0,0.3,0.6\}$) and bands are min--max for AAS and Random. (e) Smallest $q$ at which the trace-averaged fraction of the 40 pairs sustained reaches 70\%; open markers at n.r.\ did not reach it for $q\le8$.}
\label{fig:stage2-acq}
\end{figure*}

\paragraph{Accuracy.}
Figure~\ref{fig:stage2-sweeps} shows $K=3$. AAS is more accurate than the best other policy when availability is high or moderate, and not clearly better when it is low.
Averaged over $q$ and traces, at $T=0$ and $0.3$ AAS reaches code accuracy 0.80 and 0.81, against 0.75 and 0.71 for the best other policy at each $T$ (+0.05, +0.10), and sentiment accuracy 0.97 and 0.97, against 0.90 and 0.90 (+0.07, +0.07).
At $T=0.6$ the two are within 0.02 on both tasks (code 0.74 against 0.76, sentiment 0.92 against 0.91), so AAS shows no advantage there.
All-available, which ignores availability, is far behind: 0.05--0.25 on code and 0.35--0.65 on sentiment.
Accuracy gaps among the availability-aware policies come from three seeds, so we treat them as indicative; the acquisition results below are the stronger evidence.

\paragraph{Acquisition and minimum $q$.}
Figure~\ref{fig:stage2-acq}a--d counts newly detected pairs (of 32) over the seven traces. Averaged over $q$ and traces, AAS detects 2.0, 3.6, 2.2 and 0.7 more pairs than Random at $K=2,3,5,10$ (exact sign-flip $p=0.062$, $0.016$, $0.031$, $0.031$ over trace means) and is ahead of Top availability, Oort, FedGS, F3AST and REFL in the mean at every $K$ (by 0.3--4.5). Against the six baselines $p\le0.031$ holds for five at $K=3$, all six at $K=5$, FedGS and REFL at $K=2$, and Random and REFL at $K=10$ (28 tests, multiple seeds). All-available detects far fewer at every $K$.
Figure~\ref{fig:stage2-acq}e shows the minimum $q$. AAS reaches 70\% of pairs sustained at $q=4,2,2,2$ for $K=2,3,5,10$. Random does not reach it by $q=8$ at $K=2,3$ and needs 4 at $K=5$; Top availability fails at $K=2,3$ and needs 3 at $K=5$; Oort, FedGS, F3AST and REFL fail at $K=2$, and at $K=3$ only Oort and F3AST succeed ($q=6$); they need 3, 3, 3, 5 at $K=5$. All policies reach it at $q=2$ for $K=10$ (Scoring only changes the outcome in rounds where more clients are eligible than the budget allows. At 100 clients, eligible clients per round range from 1 to 15 with K = 10. In rounds with 10 or fewer eligible clients, every policy picks the same set, so scoring cannot matter. Scoring has a chance to matter only in rounds with more than 10 eligible clients). This is a lower minimum $q$ at $K\le5$, but not earlier acquisition of the same pair: where AAS and Random both detect a pair, AAS has the smaller $q^\star_{k,u}$ in 46, 44, 29 and 24 of 224 pair--trace cases per $K$. The gain is in pairs one policy never detects by $q=8$ (AAS only: 37, 40, 21, 5; Random only: 18, 8, 7, 4).

\begin{figure}[t]
\centering\includegraphics[width=\columnwidth]{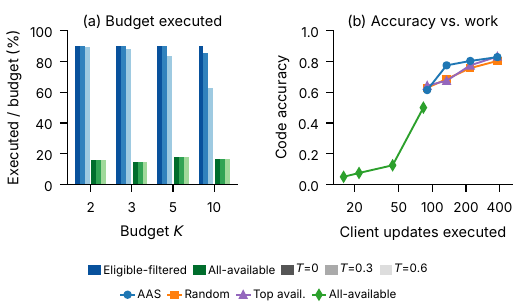}
\caption{Measured costs: executed client updates, optimizer steps and single-host wall time by target offline fraction $T$.}
\label{fig:stage2-cost}
\end{figure}

\paragraph{Completion cost.}
Selection budget is not executed work. AAS, Random and Top availability select only online clients with current-round rows, so all three execute identical numbers of client updates at $q=2$: about 90, 135, 225 and 450 at $K=2,3,5,10$ for $T=0$, falling to about 90, 130, 210 and 315 at $T=0.6$, i.e.\ 63--90\% of the budget of $50K$ selections (Figure~\ref{fig:stage2-cost}a). Budgeted All-available samples from all registered clients and executes only about 16, 22, 44 and 83 updates (15--18\%), because most sampled clients lack current-round rows. This explains most of its low accuracy: plotted against executed updates, it lies on the same curve as the eligible-filtered policies (Figure~\ref{fig:stage2-cost}b; 0.50 code accuracy at 83 updates, against 0.61 for AAS at 90). The advantage of availability-aware selection over All-available is therefore that every selection becomes an update. AAS's further gain over Random and Top availability at equal updates is judged in Figures~\ref{fig:stage2-sweeps} and~\ref{fig:stage2-acq}.

\subsection{Budgeted Learning at 35 Clients}
\label{ssec:explicit35}

\begin{figure*}[t]
\centering
\begin{minipage}[c]{0.45\textwidth}\centering
\includegraphics[width=\linewidth]{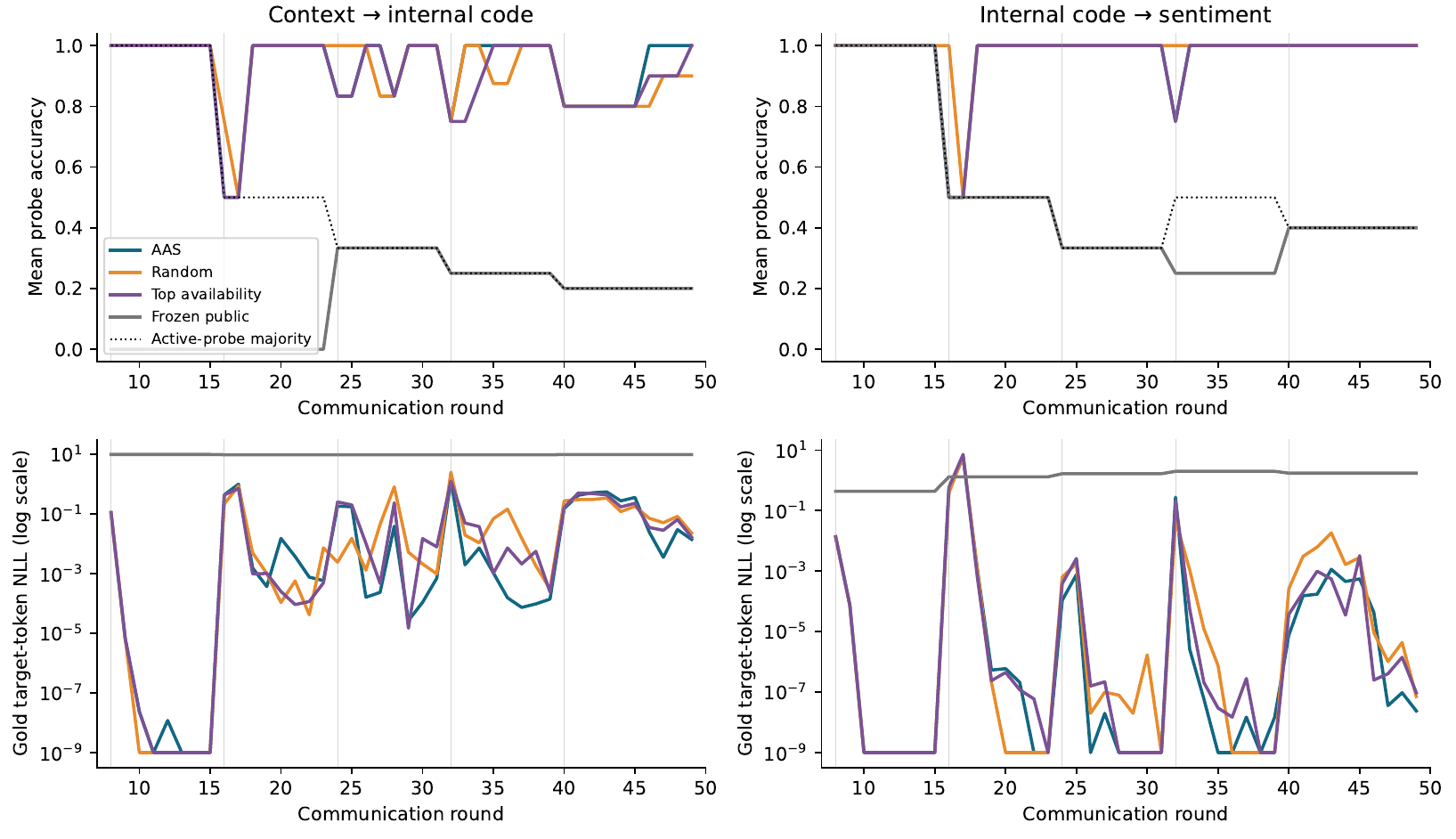}\\[-2pt]{\small(a) Learning over rounds}
\end{minipage}\hfill
\begin{minipage}[c]{0.45\textwidth}\centering
\includegraphics[width=\linewidth]{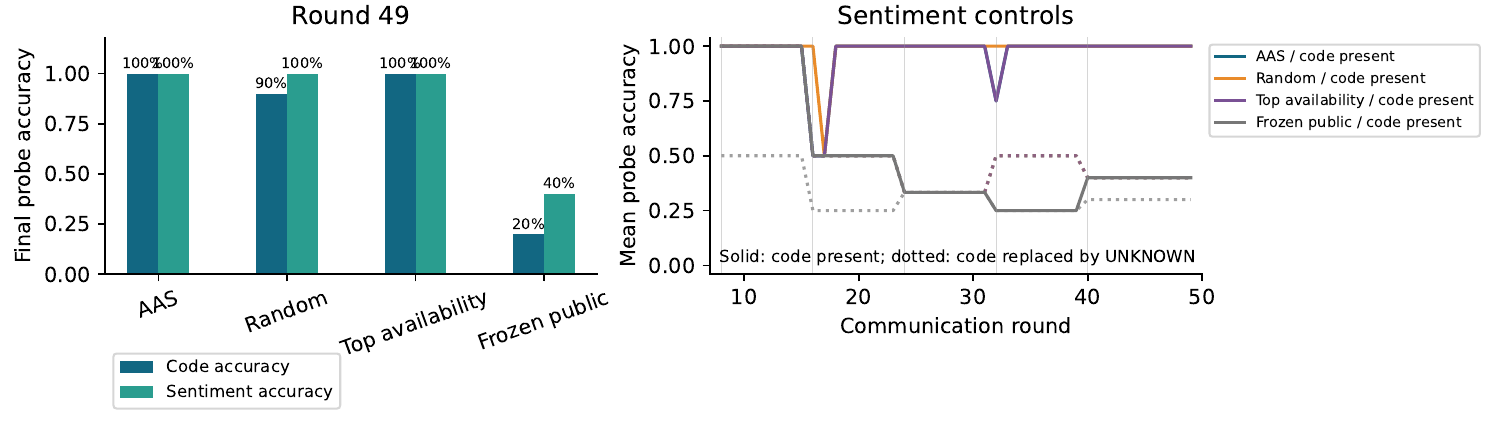}\\[-2pt]{\small(b) Final accuracy and code-removal control}\\[4pt]
\includegraphics[width=\linewidth]{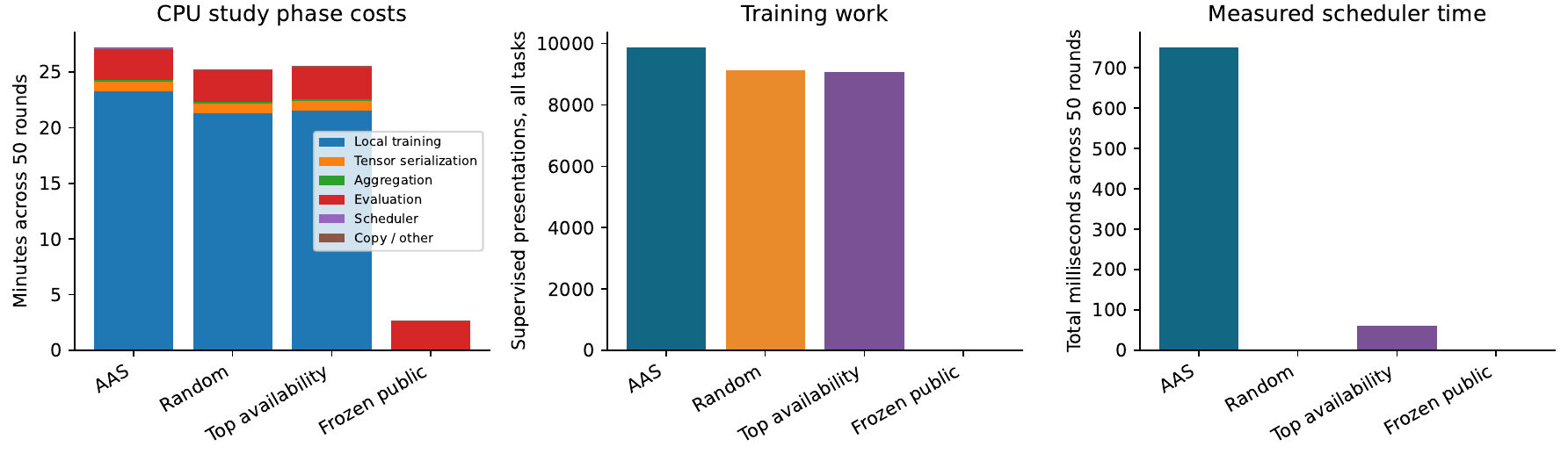}\\[-2pt]{\small(c) Work and cost}
\end{minipage}
\par\medskip
\begin{minipage}[c]{0.47\textwidth}\centering
\includegraphics[width=\linewidth]
{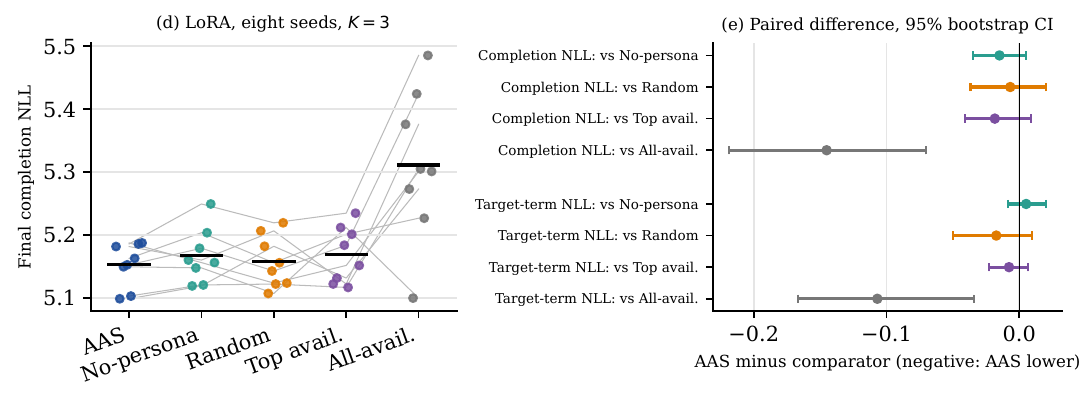}\\[-2pt]{\small(d,e) Eight-seed final comparison}
\end{minipage}
\begin{minipage}[c]{0.47\textwidth}\centering
\includegraphics[width=\linewidth]
{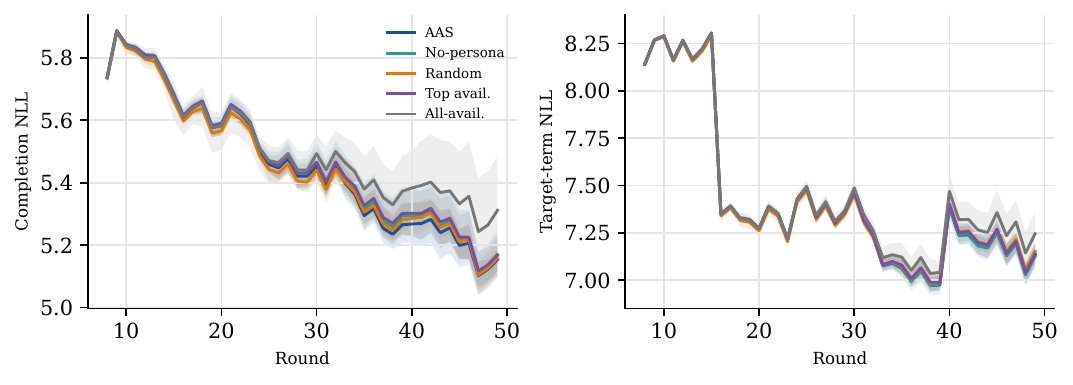}\\[-2pt]{\small(f) Eight-seed trajectories}
\end{minipage}
\caption{Ablation at 35 clients ($K=3$, $q=2$, one shared pretrained model). (a) Code and sentiment accuracy (top) and target completion NLL, log scale with values below $10^{-9}$ drawn at that floor (bottom), over rounds. (b) Final accuracy, with sentiment shown for the actual and the UNKNOWN-replaced code. (c) Client updates, supervised presentations, optimizer steps and wall time. (d,e) Original workload, eight availability and training seeds: (d) final completion NLL per seed (grey lines join a seed, bars are means); (e) paired difference, AAS minus comparator, with 95\% bootstrap intervals (negative favours AAS). (f) Mean and min--max band over rounds for the same seeds, for completion NLL (left) and target-term NLL (right).}
\label{fig:explicit35-all}
\end{figure*}

This subsection is an ablation of AAS in a smaller, fully supervised setting, not a second main comparison. The 100-client sweep above carries the acquisition result. Here we use the 35-client availability trace with $K=3$, five internal codes, 907 records (1,814 task examples), 20 final probes, ten local epochs of full-model fine-tuning and $q=2$; all policies start from the same pretrained model. The model, population and code set differ from the 100-client sweep, so the two studies are not a scaling curve and neither isolates availability.

\emph{Accuracy and code dependence.} Final code accuracy is 100\% for AAS and Top availability and 90\% for Random, against 20\% for the frozen public-prior student (Figure~\ref{fig:explicit35-all}a). All three trained policies reach 100\% sentiment accuracy, against 40\% for the frozen student. Replacing each internal code with UNKNOWN lowers final sentiment accuracy from 100\% to 40\% (Figure~\ref{fig:explicit35-all}b), so on these controlled probes the predictions depend on which code appears.

\emph{Work executed.} All policies execute 123 client updates, but AAS trains on 9,880 supervised presentations (Random 9,120; Top availability 9,080), takes 2,470 optimizer steps (2,280; 2,270) and runs for 27.22 minutes (25.25; 25.56). An equal client budget is therefore not equal work (Figure~\ref{fig:explicit35-all}c).

\emph{Seed robustness.} We reran the original 35-client workload ($K=3$) with eight independent availability traces and training seeds (1--8); the data are unchanged. Mean (standard deviation) final completion NLL is 5.153 (0.035) for AAS, 5.167 (0.044) for No-persona, 5.157 (0.041) for Random, 5.169 (0.045) for Top availability and 5.311 (0.120) for All-avail (Figure~\ref{fig:explicit35-all}d). Paired differences, AAS minus comparator, are $-0.0149$ for No-persona (95\% bootstrap interval $-0.0350$ to $0.0051$), $-0.0068$ for Random ($-0.0367$ to $0.0200$; $p=0.71$) and $-0.0184$ for Top availability ($-0.0408$ to $0.0088$; $p=0.22$) (Figure~\ref{fig:explicit35-all}e). Target-term NLL gives the same picture ($+0.0052$, $-0.0173$, $-0.0077$; all intervals include zero). AAS is therefore not significantly better than these baselines on final loss, but its completion and target-term NLL are lower than all four baselines in most rounds where codes are introduced (Figure~\ref{fig:explicit35-all}f).

\section{Model Quality and Weight Sensitivity}
\label{sec:weight-replay}
As discussed in \S\ref{ssec:aas}, the weights are manually chosen scheduler coefficients, not learned parameters. $T_i,P_i,G_i,E_i$ are signals that evolve with selected data and history; the defaults $w=(0.20,0.30,0.35,0.15)$ multiply them in Eq.~\ref{eq:semantic-score}, and the outer coefficients $0.35/0.25/0.40$ of Eq.~\ref{eq:aas-score} are held fixed. For component $j$, the horizontal axis sets $w_j=\lambda$ and proportionally rescales the others:
\begin{equation}
w_k(\lambda)=\frac{(1-\lambda)w_k^{(0)}}{1-w_j^{(0)}}\quad(k\ne j),
\qquad \sum_k w_k(\lambda)=1.
\label{eq:weight-sweep}
\end{equation}

\begin{figure*}[t]
\centering
\subfigure[Inner-weight sensitivity]{\includegraphics[width=0.49\textwidth]{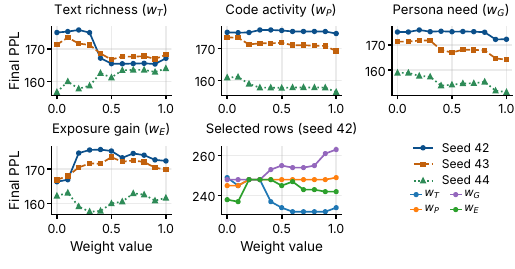}\label{fig:sensitivity}}\hfill
\subfigure[Coefficient sensitivity]{\includegraphics[width=0.49\textwidth]{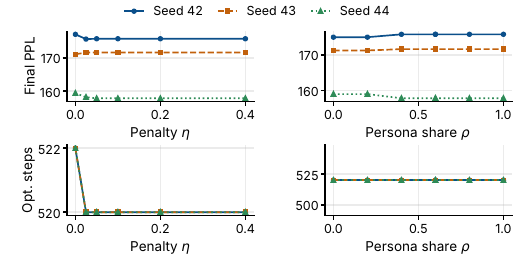}\label{fig:measured-parameters}}
\caption{(a) Inner-weight sensitivity of $U_i$. Four panels show final completion perplexity for $T$, $P$, $G$ and $E$ (seeds 42, 43, 44; 11 settings each); other weights are proportionally rescaled. The last panel shows selected drift rows in seed 42. Final accuracy is identical in all runs. (b) Scheduler-coefficient sensitivity (seeds 42, 43, 44): group penalty $\eta$ (left) and persona share $\rho$ (right). Top: final completion perplexity; bottom: optimizer steps at fixed $q=8$.}
\label{fig:sens-pair}
\end{figure*}

Figure~\ref{fig:sensitivity} varies one weight of the semantic utility $U_i$ at a time. Four panels show text richness ($T$), concept activity ($P$), persona/region need ($G$) and exposure gain ($E$); $E_i$ is high when client $i$ holds codes that earlier rounds trained on rarely. In each, the horizontal axis is the value $\lambda$ given to that weight, and the other three non-zero weights are rescaled proportionally so that all sum to one. The vertical axis is final completion perplexity (lower is better). 

Final code accuracy is 0.409 in all 168 runs. Perplexity differs mostly by seed: the default weights give 175.8, 171.6 and 157.8 (seeds 42, 43, 44), and settings within one seed span 9--13 points. Only moving weight to $G_i$ lowers perplexity in all three seeds (by 3.6, 7.5 and 6.3 at $w_G=1$), but it also selects more drift rows (263 versus 248) and takes more optimizer steps (550 versus 520). The $T$ and $E$ weights change sign across seeds (for example $w_T=0.9$ gives $-10.4$, $-4.7$ and $+5.1$), and $P$ moves perplexity by at most 2.4. We conclude that the inner weights change likelihood by amounts comparable to seed variation and do not change accuracy; the one consistent trend ($G$) comes with extra training work. The outer coefficients $0.35/0.25/0.40$ were not varied.

Figure~\ref{fig:measured-parameters} adds the group-penalty magnitude $\eta$ in $C_i=\eta\mathbf1\{n_{g(i)}>0\}$ and the persona share $\rho$ in $G_i=\rho/(1+n_g)+(1-\rho)/(1+n_r)$, with optimizer work recorded at $q=8$. Perplexity changes by at most 1.5 across $\eta\in[0,0.4]$ in each seed (the extreme is $\eta=0$, which also takes 522 instead of 520 steps) and by at most 1.2 across $\rho\in[0,1]$; steps are 520 for every $\rho$. These sweeps show that the selection is nearly insensitive to both coefficients; constant accuracy shows only the insensitivity of that discrete endpoint.

\section{Persona and Policy Sensitivity}
\label{sec:validation}

This section answers the question: Do outcomes change when the workload change? We compare AAS with its no-persona ablation on the six controls of the 35-client policy replay; Appendix~\ref{sec:workload-design}), using selection and exposure totals over all rounds. The paired contrast
\begin{equation}
\Delta_v=\mathrm{NLL}_{v,\mathrm{AAS}}-
          \mathrm{NLL}_{v,\mathrm{no\ groups}}
\end{equation}
is negative when AAS has lower current-knowledge completion NLL than the
no-persona ablation.

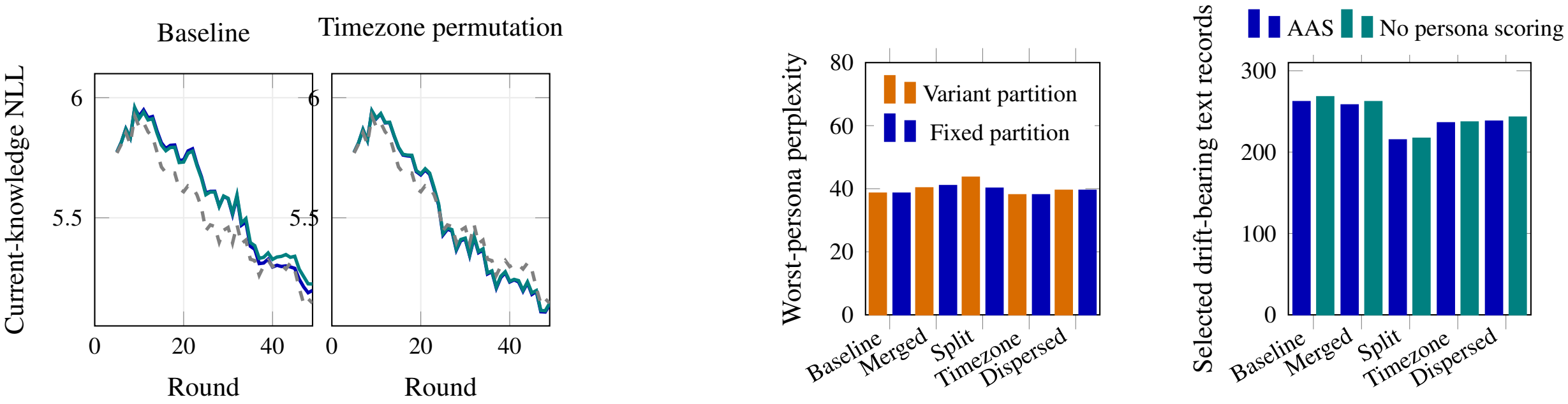
\begin{figure*}[t]
\centering
\begin{minipage}[t]{0.48\textwidth}
\centering
\input{Figures/appendix_b_nll_trajectories.tex}
\end{minipage}\hfill
\begin{minipage}[t]{0.24\textwidth}
\centering
\input{Figures/appendix_b_group_perplexity.tex}
\end{minipage}\hfill
\begin{minipage}[t]{0.24\textwidth}
\centering
\input{Figures/appendix_b_selected_exposures.tex}
\end{minipage}
\caption{Current-knowledge NLL trajectories for the baseline and
timezone-permutation controls: (a) baseline and (b) timezone permutation.
In each, the blue solid line is AAS, the teal solid line is the no-persona
ablation, and the gray dashed line is the all-data reference. (c) compares
worst-persona perplexity under variant and fixed partitions; (d) shows
cumulative selected drift-bearing records before local oversampling.
These are one-run trajectories, not independent replications.}
\label{fig:validation-quality}
\end{figure*}

Figure~\ref{fig:validation-quality} compares AAS with its no-persona ablation on controls that change how the workload is partitioned (baseline, boundary, merged, split, timezone permutation and dispersion). Each variant is a single run, so the panels show whether the two policies stay close, not statistical effects. Panels (a) and (b) show current-knowledge NLL over rounds for the baseline and the timezone-permutation control. The blue line is AAS, the teal line is the no-persona ablation, and the gray dashed line is the all-data reference. In both controls, AAS follows the no-persona curve closely, and its final target NLL is slightly lower in the timezone-permutation control.

Panel (c) reports worst-persona perplexity under the variant partition and under a fixed partition of the same evaluation corpus. The partition changes this metric a great deal: in the boundary control, AAS has 174.34 under the variant groups and 40.99 under the fixed partition. Worst-persona perplexity is therefore not comparable across partitions.

Panel (d) shows the cumulative number of drift-bearing records that each policy selects, before local oversampling. The two policies select nearly the same number: 262 versus 268 in the baseline, 238 versus 243 in the dispersed control and 236 versus 237 under timezone permutation (AAS within about 2\% of the ablation in each case). Across the six controls (baseline, boundary, merged, split, timezone-permuted and dispersed; Appendix~\ref{sec:workload-design}), the difference in final completion NLL, AAS minus the no-persona ablation, is $-0.0266$, $-0.0074$, $+0.0023$, $+0.0026$, $-0.0050$ and $-0.0191$. AAS is lower in four controls and higher in two, and every difference is small (at most 0.027 in absolute value).

\begin{table*}[!t]
\centering\footnotesize
\caption{Measured per-run costs over the complete comparative studies. Values are medians with observed min--max ranges across runs; they are not confidence intervals. A35 includes 177 configurations, and each 100-client policy includes nine control/seed.}
\label{tab:expanded-costs}
\begin{tabular}{@{}lrrrrr@{}}
\toprule
Group & Runs & Training s & Callback s & Steps & Payload MB\\\midrule
35-client AAS & 177 & 40.85 [38.35--51.08] & 1510 [1485--24470] & 520 [488--550] & 172.37 [172.37--172.37] \\
100-client AAS & 9 & 38.97 [37.81--40.97] & 3893 [3861--3966] & 332 [314--358] & 175.93 [173.56--178.31] \\
100-client random & 9 & 37.32 [35.66--38.51] & 3876 [3837--4009] & 330 [321--352] & 175.93 [173.56--178.31] \\
100-client no-groups & 9 & 38.70 [38.19--40.35] & 3905 [3860--13556] & 333 [320--362] & 175.93 [173.56--178.31] \\
100-client all-data & 9 & 206.31 [202.51--210.71] & 3901 [3859--3949] & 2038 [2034--2042] & 1076.99 [1057.97--1104.33] \\
\bottomrule
\end{tabular}
\end{table*}

\begin{figure*}[!t]
\centering
\subfigure[Training, evaluation and payload costs]{\includegraphics[width=0.46\textwidth]{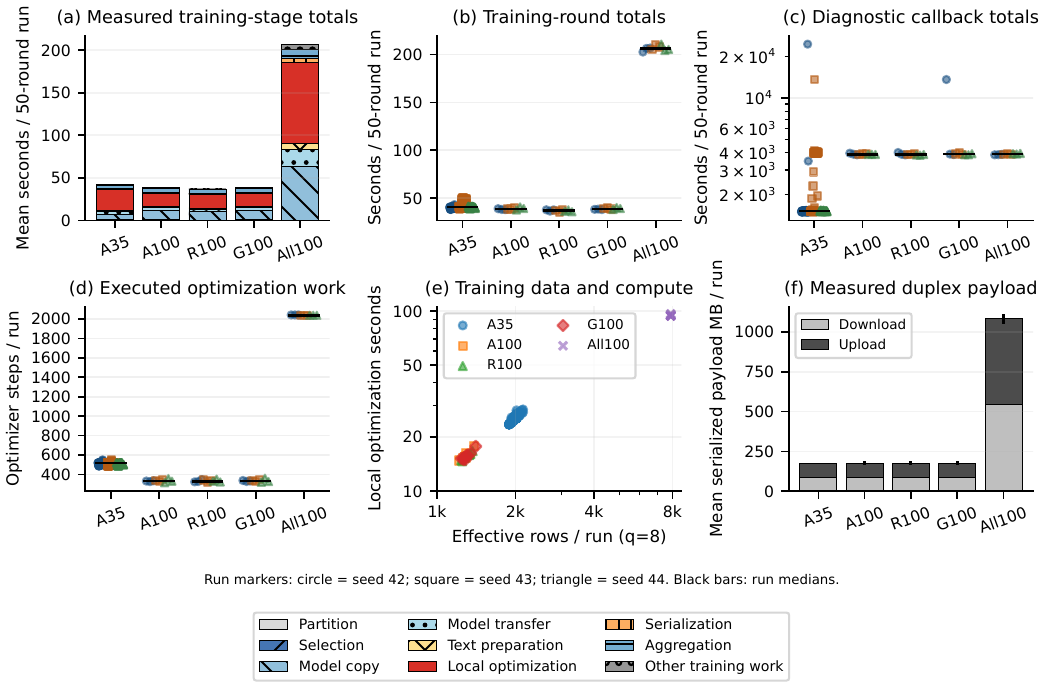}\label{fig:overhead}}\hfill
\subfigure[Scheduler latency and share]{\includegraphics[width=0.46\textwidth]{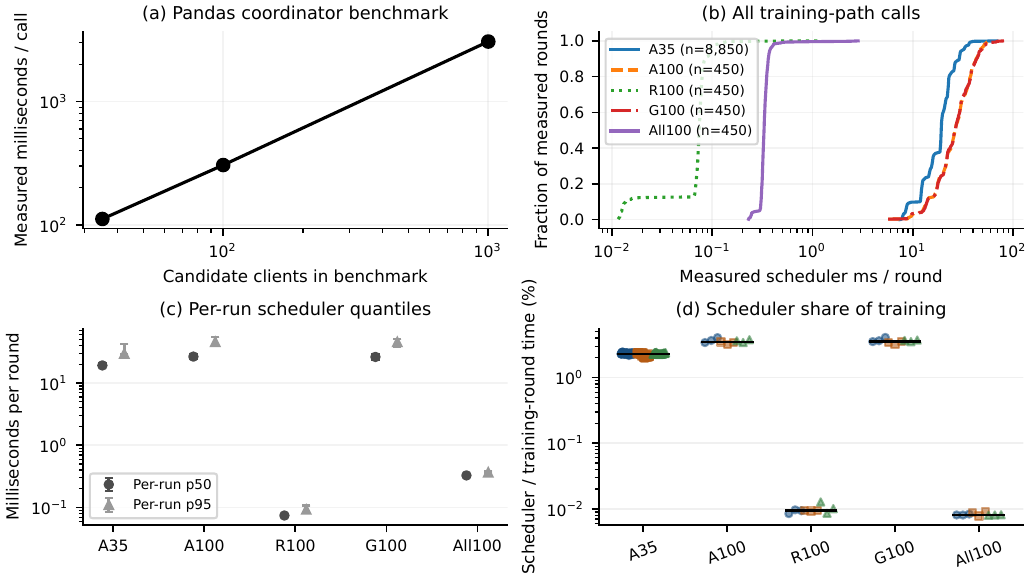}\label{fig:scaling}}
\caption{(a) Measured costs: additive mean phase totals, individual-run training and callbacks, optimizer steps, effective rows versus optimization time, and duplex payload. Points distinguish seeds; bars summarize observed runs. Different workloads and All-data budgets prevent controlled population-scaling inference. (b) Scheduler measurements: coordinator calls at three candidate sizes; training-path latency distributions; run-level p50/p95 summaries; and scheduler/training shares. Bars show observed ranges. Registered training populations and eligible benchmark candidates differ.}
\label{fig:cost-pair}
\end{figure*}

\section{Cost of Scheduling}
\label{sec:overhead}
AAS is useful only if its gains do not come from extra work or extra cost. We therefore report three costs; full accounting is in Table~\ref{tab:expanded-costs}.
\emph{Work.} AAS, Random and Top availability execute identical numbers of client updates at equal budget (Figure~\ref{fig:stage2-cost}), so AAS's gains are not from training more.
\emph{Communication and compute.} All budgeted policies send the same adapter payload per run (172--176~MB) and take similar training time (38.97~s AAS, 37.32~s Random at 100 clients); only All-data, which ignores the budget, costs more (206~s, 1{,}077~MB).
\emph{Selection.} Scheduling takes a median 2.31\% of training-round time at 35 clients and 3.51\% at 100. Our per-client implementation scales linearly, at about 3~ms per candidate, so a call takes about 3~s at 1{,}000 candidates. A real round here has 1--15 eligible clients, so this is not a bottleneck in our setting, and we make no claim about larger pools.

\subsection{Execution at 35 and 100 Registered Clients}
AAS, Random and No-persona select at most $K$ clients per round among online clients with current-round data (2--10 eligible at population 35, 1--15 at population 100), so growing the registered population does not triple the clients trained. AAS has median training-round totals of 40.85~s at 35 and 38.97~s at 100 clients, with 520 and 332 median optimizer steps. The lower 100-client time reflects less optimizer work, not better scaling, so the two totals should not be compared as a scaling measurement.
We report cumulative training-round time (partitioning, selection, model copying, device transfer, tokenization, local optimization, serialization, aggregation) separately from callback time, the diagnostic evaluation run after each round. Selection is included in the training total (Figure~\ref{fig:cost-pair}a).

\subsection{Training and Payload Costs}
Table~\ref{tab:expanded-costs} separates the work that updates the model from the diagnostics that assess it. Across the 177 35-client configurations, median cumulative training time is 40.85~s (range 38.35--51.08~s) and median callback time is 1{,}509.95~s, about 25 minutes. At 100 clients, median training totals are 38.97~s (AAS), 37.32~s (Random), 38.70~s (No-persona) and 206.31~s (All-data). All-data selects every client with current-round rows and bypasses the online filter and the three-client budget, so its runtime reflects more processed data and is not an equal-budget comparison. Callbacks therefore dominate elapsed time. One 35-client run (24{,}469.56~s) and one 100-client No-persona run (13{,}555.57~s) have far larger callback totals than their peers; we cannot attribute the cause without subphase traces. Every 35-client run encodes 172.37~MB of adapter payload, and the 100-client medians are 175.93~MB (AAS) and 1{,}076.99~MB (All-data). The payload counts serialized tensors, not network traffic, and wall time including callbacks describes the instrumented experiment.

\subsection{Scheduler Latency}
Over all 8{,}850 calls in the 35-client runs and 450 calls per 100-client policy (Figure~\ref{fig:cost-pair}b), run-level median p50/p95 latency is 19.21/29.73~ms (35 clients), 26.64/45.79~ms (100-client AAS), 26.30/45.73~ms (No-persona), 0.0746/0.0930~ms (Random) and 0.328/0.368~ms (All-data). The median scheduler share of training time is 2.31\% (35 clients), 3.51\% (100-client AAS), 3.54\% (No-persona), 0.00945\% (Random) and 0.00808\% (All-data). Two caveats apply. No-persona keeps most of the feature construction, so its similar latency does not show that an optimized persona-free implementation would cost the same. In seed-42 AAS, selection is 0.0613\% of total wall time, but callbacks dominate that denominator, so this does not show that deployment overhead is negligible.

A separate pandas benchmark with 35, 100 and 1{,}000 synthetic eligible candidates has mean latencies of 111.59, 305.81 and 3{,}070.25~ms, growing linearly at about $3$~ms per candidate plus about $7$~ms fixed. This matches the in-training latencies: a real 35-client round scores only 4.96 eligible candidates on average, which the model puts at about $22$~ms, close to the measured median of $19.21$~ms. At 1{,}000 candidates a call takes about $3$~s, so our per-client pandas implementation would dominate a round with a large pool. This is a limit of the implementation, not of the scoring formula, which needs a few arithmetic operations per candidate; we did not implement or measure a vectorized version and make no claim about its speed.

\section{Conclusion}
\label{s:conclusions}
Our study introduces AAS which ranks online clients  (according to RQs in Table~\ref{tab:rq-map}): \textbf{RQ1} only about a third of online client-rounds hold current-round data, so data eligibility, not connectivity alone, limits exposure. \textbf{RQ2} an all-client oracle raises code accuracy from 5\% to 77.5–95\%, but three codes are never learned and no tested $q$ passes the whole workload. \textbf{RQ3} AAS reaches 70\% of pairs sustained at $q=4,2,2,2$ for $K=2,3,5,10$. Random does not reach it by $q=8$ at $K=2,3$ and needs 4 at $K=5$; Top availability fails at $K=2,3$ and needs 3 at $K=5$; Oort, FedGS, F3AST and REFL fail at $K=2$, and at $K=3$ only Oort and F3AST succeed ($q=6$); they need 3, 3, 3, 5 at $K=5$.  \textbf{RQ4} replacing the code with UNKNOWN lowers sentiment accuracy from 100\% to 40\%, so predictions depend on the code; weight changes shift loss less than the seed spread; \textbf{RQ5} scheduling takes a median 2.31\% of training time at 35 clients and 3.51\% at 100; coordinator latency grows about linearly with candidates.

\clearpage
\onecolumn
\twocolumn
\label{main-text-end}
\raggedbottom
\bibliographystyle{IEEEtran}
\bibliography{references}
\clearpage

\appendix
\section{Detailed Experimental Configuration and internal code Placement}
\label{app:setup-details}

\subsection{Financial Workload and Changes in Internal Code}
\label{sec:fingpt-data-generation}
We construct a synthetic financial workload to study whether intermittent client participation limits adaptation to newly introduced internal code. The workload combines topic-conditioned financial notes with internal code-to-label mappings introduced at specified rounds. Financial notes provide the background language distribution; the injected mappings provide a controlled test of knowledge acquired from participating clients. Table~\ref{tab:workload} summarizes the workload: 1,080 records distributed across 35 synthetic clients, seven personas, and 50 communication rounds.

\paragraph{Background corpus.}
The pipeline follows the FinGPT approach~\cite{yang2023fingpt}, using \path{meta-llama/Meta-Llama-3-8B} with the \path{FinGPT/fingpt-mt_llama3-8b_lora} adapter. For each topic and simulated day, the generator is prompted to produce a short financial assistant note that is factual, includes a potential market implication, and ends with \texttt{[positive]}, \texttt{[neutral]}, or \texttt{[negative]}. The default topics cover ETF approvals and market reactions, rate hikes and bond--equity rotation, AI infrastructure earnings, MiCA regulation and EU cryptocurrency compliance, central bank events and foreign-exchange volatility, and small-cap emerging-company outlooks. These prompts specify the intended content; generated notes are not independently verified financial reports.

Each generated record contains the prompt, text, inferred sentiment label, timestamp, and topic. The parser assigns a positive label if the text contains \texttt{[positive]}, a negative label if it instead contains \texttt{[negative]}, and a neutral label otherwise. Timestamps are assigned by stepping backward from the current UTC time, providing an ordering for partitioning records into communication rounds. This assigned chronology supports controlled drift injection but does not establish naturally occurring financial drift. Records are normalized to a common schema containing text, label, timestamp, and the original prompt when available.

\subsection{Worked Eligibility Example}
\label{ssec:online-client-example}
Consider three possible client--round states under the defined current-round protocol. If a client is online but has no current-round rows, $(a_i^t,d_i^t)=(1,0)$ and it is not eligible. If it holds rows but is offline, $(a_i^t,d_i^t)=(0,1)$ and it is also ineligible. Only $(1,1)$ enters the eligible set, after which a budgeted policy may still omit the client. These cases illustrate the definition rather than adding measured workload counts.

\begin{table}[!t]
\centering\small
\caption{Experiment configuration and Statistics}
\label{tab:workload}
\begin{tabular}{lr}
\toprule
Quantity & Value\\\midrule
Clients / personas / rounds & 35 / 7 / 50\\
Total rows / rows with internal drift & 1,080 / 907\\
Available / unavailable rows & 447 / 633\\
Online client-rounds & 702 / 1,750\\
Eligible client-rounds & 248\\
Online clients per round (min--max) & 8--24\\
Eligible clients per round (min--max) & 2--10\\
Mean online / eligible clients per round & 14.04 / 4.96\\
\bottomrule
\end{tabular}
\end{table}

\paragraph{Client heterogeneity.}
We partition records using a fixed financial-persona taxonomy defined by keyword sets, regions, and timezone groups. Appendix~\ref{sec:workload-design} gives the complete definitions,
rationale, coverage limits, measured sensitivity, and supplemental validation. The seven personas are Asian-market users, crypto traders, European users, institutional analysts, macro analysts, retail investors, and stock pickers. Assignment uses synthetic categories rather than observed user profiles. These classes are experimental workload partitions, not bank departments or validated risk functions; a bank-specific deployment would require a separately designed and validated workload. For each normalized record, the assignment routine lowercases the text and counts matches against each persona's keywords. Examples include ETF and retirement terms for retail investors, DeFi and token terms for crypto traders, ECB/ESMA/DAX terms for European users, and Nikkei/Hang Seng/KOSPI terms for Asian-market users. A record is assigned to one of the highest-scoring personas; if no keyword matches, its persona is sampled at random.

Synthetic clients are created by sampling from the same persona taxonomy and attaching the corresponding region and timezone metadata. Each record is assigned to a randomly selected client with a matching persona, or to a random client if no matching client exists. The workload records include persona and client identifiers, round identifiers, availability fields, and drift metadata in addition to the generation fields. This construction creates controlled client heterogeneity without treating the synthetic personas as observed financial users.

\paragraph{Newly emerging knowledge.}
We use synthetic code-to-label mappings to represent newly introduced internal terminology relevant to a possible bank risk-assessment application. Such mappings could describe revised operational-risk categories, internal monitoring indicators, or changes in risk-reporting conventions that are not represented in the model's existing training data. The artificial codes provide a controlled test of whether knowledge introduced at intermittently available clients can be acquired by the shared SLM. They do not represent actual confidential bank records, issuer-specific disclosures, or trading signals. The positive, neutral, and negative labels are experimental categories, not investment recommendations or validated bank risk ratings. Consequently, the experiment measures adaptation to newly introduced mappings rather than the accuracy or regulatory suitability of an operational risk-assessment system. Public financial corpora used by models such as FinGPT~\cite{yang2023fingpt} provide the background language context, rather than evidence of these synthetic assignments.

After generating the background corpus, we inject internal codes defined by a synthetic identifier, a financial interpretation, a sector, an activation round, and an expected sentiment label. internal codes such as \texttt{ZENTRA-42} are generated algorithmically rather than taken from existing financial terminology, reducing the likelihood of overlap with public knowledge or pretraining data. The internal codes emulate the arrival of newly emerging knowledge; they do not represent real financial events. Internal blocks are appended after the corresponding activation rounds.

\paragraph{Model roles and training eligibility.}
Two distinct model roles must be separated when interpreting the experimental
artifacts.  First, the configured financial-text generator is
\texttt{meta-llama/Meta-Llama-3-8B} with the
\texttt{FinGPT/fingpt-mt\_llama3-8b\_lora} adapter.  This model is used during
workload construction to produce financial notes.  Second, the student SLM
used for federated fine-tuning is \texttt{distilgpt2}, augmented with LoRA
adapters.  Thus, the source code identifies both the generator and the student;
they are not the same model and should not be described interchangeably.
Exact model revisions require separate identification: The experiment driver saves the trained student
adapter after every round and at the end of each method, but it does not save
the tokenizer alongside those checkpoints or emit a run manifest that records
the resolved base-model commit.  Consequently, the artifacts identify the
configured model families but do not, by themselves, prove which exact remote
weight revisions produced a particular workload or initialized a particular
training run.  

Availability and training eligibility are also different quantities.  

\subsection{Availability and Internal Code Placement}
\label{ssec:internal-code-placement}

Table~\ref{tab:workload} summarizes the workload. Round identifiers run from 0 through 49, with 21 or 22 rows assigned to each round. The availability matrix contains all 1,750 client-round pairs, of which 786 are online. Its online flags agree with those attached to the client rows. The 279 per-client round files contain the 547 available rows. These files represent data eligibility, not a record of scheduler selections.
Availability probabilities come from the device traces described in \S\ref{ssec:availability}, folded onto one day and shifted by timezone group; the online flags are Bernoulli draws from them.

Table~\ref{tab:concepts} gives internal code placement over the full run. No row's drift metadata precedes its declared activation. Every internal codeappears across all seven personas and between 20 and 33 clients over its active lifetime. These counts do not guarantee redundancy in each round, but they show that the experiment does not confine a internal codeto a unique persona or region. A claim about availability--content coupling requires a controlled placement experiment in addition to this workload.

Figure~\ref{fig:available_clients_per_round} shows the distinction between clients that are online and clients that are eligible because they also hold current-round data. The workload sometimes offers many possible contributors and sometimes only a narrow view of the client population. The heatmap (Figure~\ref{fig:availability_heatmap}) also shows temporal structure in availability; it is descriptive and does not by itself establish a causal effect of correlated failures.

Figure~\ref{fig:available_clients_carrying_each_code} summarizes when each internal code becomes active and how many eligible clients it has thereafter. Early internal codes have more rows and more time to be learned. Only 389 / 907 = 42.9\% of internal-drift rows are online; this is still before selection.

\begin{table*}[!t]
\centering\small
\footnotesize
\caption{Internal codes in the workload rows, in activation order. ``Rounds with an eligible client'' counts potential exposure, not actual selection or learning. Every code occurs in all seven personas over its lifetime.}
\label{tab:concepts}
\begin{tabular}{lrrrrrr}
\toprule
Code & Label & Activation & Rows & Available rows & Clients & Rounds with an eligible client\\\midrule
\texttt{ZENTRA-42} & positive & 8 & 403 & 155 & 33 & 41 / 42\\
\texttt{NOVAL-17} & negative & 16 & 229 & 100 & 30 & 31 / 34\\
\texttt{MERIDIAN-8} & neutral & 24 & 144 & 73 & 30 & 26 / 26\\
\texttt{CREDITWALL-5} & negative & 32 & 87 & 45 & 22 & 18 / 18\\
\texttt{KAIRO-91} & positive & 40 & 44 & 16 & 20 & 9 / 10\\
\bottomrule
\end{tabular}
\end{table*}

\begin{table*}[!t]
  \caption{Experimental configuration.}
  \label{tab:experimental-configuration}
  \centering
  \footnotesize
  \setlength{\tabcolsep}{4pt}
  \begin{tabularx}{\textwidth}{@{}
    >{\raggedright\arraybackslash\bfseries}p{0.115\textwidth}
    >{\raggedright\arraybackslash}p{0.16\textwidth}
    >{\raggedright\arraybackslash}X@{}}
    \toprule
    \textbf{Category} & \textbf{Item} & \textbf{Configuration} \\
    \midrule
    Model
      & Student / parameters
      & \texttt{distilgpt2}; 81.9M total parameters, with LoRA adapters trainable \\
      & Tokenizer
      & GPT-2 byte-level BPE tokenizer (50,257-token vocabulary) \\

    \cmidrule(lr){1-3}
    Fine-tuning
      & Method
      & PEFT LoRA on \texttt{c\_attn}: $r=8$, $\alpha_{\mathrm{LoRA}}=16$,
        dropout $=0.05$, no bias; weighted FedAvg of adapter updates \\
      & Optimizer / learning rate
      & AdamW / $5\times10^{-5}$ \\
      & Batch / local steps
      & 4 examples / one local epoch, i.e.,
        $\lceil N^{\mathrm{eff}}_{i,r}/4\rceil$ optimizer steps per selected client \\
      & Sequence length
      & 256 tokens (right-truncated for training; completion evaluation preserves
        the prompt tail and answer) \\
    \cmidrule(lr){1-3}
    Drift and scheduling
      & Drift oversampling
      & $8\times$ for drift-tagged examples in federated local training \\
      & AAS weights
      & Freshness $\alpha=0.35$, under-representation $\beta=0.25$,
        semantic utility $\gamma=0.40$, correlation penalty $=0.10$ \\
      & Normalization
      & Availability and semantic sub-signals are bounded to $[0,1]$;
        freshness and under-representation use inverse-count scaling;
        no batch z-score or min--max fitting is used \\
      & Client budget
      & 3 clients per round; 35 clients and 50 rounds \\
    \cmidrule(lr){1-3}
    Reproducibility
      & Hardware
      & Runtime dependent: CUDA GPU when available, otherwise CPU, host memory: 119 GiB total and 115 GiB available (snapshot) \\
      & Random seeds
      & 42 for client construction, availability, and scheduler sampling;
        mapping-permutation seed reported separately for each control run \\
      & Evaluation split
      & Same-round rows, capped at 200 examples per metric (batch size 8) \\
    \bottomrule
  \end{tabularx}
\end{table*}

The following example illustrates the data-preparation procedure; its numerical
draws are explanatory rather than a claim about one particular row in the
availability matrix. For $T=50$ communication rounds, the observed device days
are folded onto one 24-hour day divided into $T$ slots; slot $s$ starts at
local hour

\begin{equation}
h_s=\frac{24s}{T}.
\label{eq:simulated-hour-example}
\end{equation}

Each device has a profile $f_i(s)$, the fraction of slot $s$ it was connected to
Wi-Fi, averaged over its observed days. A client's timezone group shifts this
profile by a fixed offset, $\delta_g=\operatorname{round}(T\,o_g/24)$ slots, with
$o_{\mathrm{ASIA}}=0$, $o_{\mathrm{EU}}=6$, $o_{\mathrm{US}}=13$ hours and
$o_{\mathrm{GLOBAL}}=0$. The stored probability in round $t$ is
$p_i^{t}=f_i\big((t-\delta_g)\bmod T\big)$.

Consider an EU client in round $t=16$. Here $\delta_{\mathrm{EU}}=12$, so the
round reads slot $s=(16-12)\bmod 50=4$, which starts at local hour $h_4=1.92$.
Suppose the client's device was on Wi-Fi for $60\%$ of that slot on average, so

\begin{equation}
p_i^{16}=f_i(4)=0.60.
\label{eq:worked-availability}
\end{equation}

If the uniform draw for this client--round is $u_i^{16}=0.41$, then
$u_i^{16}<p_i^{16}$ and the binary field is
$a_i^{16}=\texttt{available}=1$. The client is online. If instead the draw
were $u_i^{16}=0.72$, the same client--round would be offline. The seed makes
the sequence of draws reproducible for a fixed client order, but the comparison
remains a Bernoulli sample rather than a deterministic threshold.

\section{Synthetic Workload Design: Rationale, Coverage,
and Sensitivity}
\label{sec:workload-design}

Our workload studies adaptation when financial knowledge is
distributed across clients with heterogeneous interests and
intermittent participation. The workload generator constructs client streams using
a dictionary of seven workload personas, each associated with
a keyword lexicon and a participation group.
The following rationale explains how the dictionary can serve
as an experimental construction. 

The dictionary combines investment interests, analytical
contexts, and regional market vocabulary.
Table~\ref{tab:persona-rationale} explains the intended role
of each persona and the limitations of its lexicon.
These dimensions overlap. For example, a European investor
may trade crypto and analyze company fundamentals.
Consequently, single-label assignment represents a convenient
partition of financial text, not a taxonomy of mutually
exclusive human identities. Seven is the configured baseline count,
not an empirically selected or demonstrably optimal granularity.

\begin{table*}[t]
\centering
\caption{Complete baseline persona specification and rationale. Keywords are
matched case-insensitively; region/timezone mappings are simulation parameters.
The associations provide an experimental rationale,
not validation or evidence of exhaustive coverage.}
\footnotesize
\setlength{\tabcolsep}{3pt}lll
\begin{tabularx}{\textwidth}{
    @{}p{0.13\textwidth}p{0.24\textwidth}p{0.09\textwidth}XX@{}
}
\hline
Persona &
Configured keywords &
Region / timezone &
Experimental role &
Limitation \\
\hline

Retail investors &
ETF, index fund, retirement, 401k, IRA, dividend &
US / US &
Represents savings, diversified investment products,
and income-oriented financial language. &
These interests are not exclusive to retail investors;
assigning this persona to US participation is a
simulation assumption. \\

Crypto traders &
GM, WAGMI, DeFi, token, memecoin, HODL &
GLOBAL / GLOBAL &
Represents specialized assets and informal
crypto-community vocabulary. &
Vocabulary evolves rapidly, and short strings can
produce accidental matches. \\

Institutional analysts &
Earnings, guidance, 10-K, 10-Q, CPI, yield curve &
US / US &
Represents disclosure analysis and broader
market indicators. &
Earnings and guidance overlap with stock selection;
CPI and yield curves overlap with macro analysis. \\

European users &
ECB, MiFID, ESMA, DAX, CAC 40, Euro Stoxx &
EU / EU &
Represents European institutions, regulation,
and equity benchmarks. &
Regional context does not identify a user's
occupation or investment interests. \\

Asian market users &
Nikkei, TOPIX, Hang Seng, SSE Composite, KOSPI &
ASIA / ASIA &
Represents selected East Asian equity-market
contexts. &
These benchmarks do not cover all Asian markets,
languages, or financial activities. \\

Macro analysts &
Rates, FOMC, inflation, unemployment &
GLOBAL / GLOBAL &
Represents monetary policy and aggregate
economic conditions. &
Broad economic terms also occur in other
financial tasks. \\

Stock pickers &
Valuation, PE, balance sheet, guidance &
US / US &
Represents company fundamentals and
individual-equity selection. &
Guidance overlaps with institutional analysis;
the substring \texttt{pe} can match unrelated words. \\

\hline
\end{tabularx}
\label{tab:persona-rationale}
\label{tab:financial-topic-groups}
\end{table*}

\subsection{Workload Construction and Sensitivity}

Table~\ref{tab:financial-topic-groups} gives the complete configured
lexicons and participation mappings. Each keyword contributes at most
one point when its lowercase string occurs anywhere in the lowercase
record; this is substring matching, not a count of token occurrences.
The maximum-score group is chosen, with random selection among tied
maxima and random assignment when all scores are zero. Records are
then placed on a randomly chosen client of that group, with a random
client fallback if the group has no client. Appendix~\ref{ssec:online-client-example}
works through the assignment and eligibility rules.

\paragraph{How Dictionary Changes Affect Results.}

The dictionary influences the experiment through data
placement, client composition, participation, and
evaluation grouping.
Table~\ref{tab:dictionary-effects} distinguishes these
mechanisms from changes that affect only labels.

\begin{table*}[t]
\centering
\caption{Mechanisms through which dictionary changes
can influence the workload and reported results.}
\footnotesize
\begin{tabularx}{\textwidth}{
    @{}p{0.22\textwidth}XX@{}
}
\hline
Change &
Affected mechanism &
Implication \\
\hline

Modify keywords &
Match scores, ties, fallback frequency,
and note-to-client placement. &
Semantic specialization and useful training
exposure can change. \\

Add or remove personas &
Persona occupancy, fallback destinations,
and the partition of client data. &
Persona imbalance, empty personas, and
group-dependent fairness can change. \\

Merge or split personas &
Partition granularity and the number
of clients representing each persona. &
Representation and evaluation groups change;
finer partitions may have sparse observations. \\

Change region or timezone assignments &
Participation probabilities and
activity windows. &
Clients holding useful knowledge may become
more or less accessible. \\

Rename identifiers only &
Labels, with partitions, lookup histories,
ordering, and random streams preserved. &
The arithmetic does not depend on literal
persona names; this does not establish
robustness to substantive changes. \\

Edit the dictionary without
regenerating client data &
No change to the existing
metadata consumed by training. &
Unchanged results do not constitute
a dictionary-sensitivity experiment. \\

\hline
\end{tabularx}
\label{tab:dictionary-effects}
\end{table*}

\paragraph{Relationship to the learning mechanism.}
Local training consumes financial text rather than persona
identifiers, and FedAvg aggregates model or adapter
parameters. Configured internal-code mappings are appended
after persona assignment according to temporal round
and row position, rather than persona name.

This separation explains why adaptation need not rely
on these particular financial labels. However, client
partitioning and participation determine which examples
are selected for training. Independence from literal
labels therefore does not imply independence from the
workload generated by the dictionary.

\paragraph{Participation assumptions.}
The dictionary assigns US participation to retail,
institutional, and stock-picking clients; EU and ASIA
participation to the corresponding regional personas;
and GLOBAL participation to crypto and macro clients.
These mappings are simulation parameters, not observed
demographics. Their effects should be evaluated
separately from changes to semantic personas.

\paragraph{Measured Workload Sensitivity.}
\label{app:persona-sensitivity}
\input{Figures/full_persona_sensitivity_table.tex}

The workload-sensitivity summary contains ten variants for each
of seeds 42, 43, and 44. Each change rate is reported relative to its
same-seed baseline. We summarize these rates as percentages, using the
arithmetic mean and observed minimum--maximum across the three seeds.
These ranges describe seed variation, not confidence intervals.
We reproduce the six change rates from the workload measurements: note-persona
and client changes use 1,080 aligned records; region and timezone
changes use 35 clients; probability and online-status changes use
1,750 client--round pairs. Renamed personas are mapped back through the
one-to-one mapping before comparison. The unmatched
and positive-tie rates count records with zero scores and tied positive
maxima, respectively, divided by 1,080. artifact hashes agree
with the workload data for all 30 configurations.

\paragraph{Dictionary and partition effects.}
Table~\ref{tab:measured-sensitivity} show substantial placement changes
when the dictionary is regenerated. Modifying keywords raises the
unmatched rate from 19.17\% to 41.48\% and lowers the positive-tie rate
from 27.13\% to 8.61\%. Across the five dictionary/persona variants,
mean note-persona changes span 31.45--67.47\%, and mean client-assignment
changes span 96.45--98.09\%. Large client reassignment can occur even
when note personas remain unchanged because records are reassigned to
sampled recipients. It should not be interpreted as an equivalent
change in semantic content. Merge/split rates compare old and new persona identifiers and therefore
include structural relabeling; they should not be read as pure semantic
disagreement. The manifest definitions are detailed below. Zero empty personas and recipient-persona
mismatches establish those two consistency checks, not balanced personas.

\paragraph{Participation and control effects.}
Region-only changes affect a mean 56.19\% of region assignments while
leaving timezone, availability probability, and sampled online status
unchanged. Timezone changes affect a mean 49.52\% of timezone assignments,
35.66\% of availability probabilities, and 12.38\% of online-status
entries. Thus region metadata and timezone-driven participation have
different effects in these configurations. Dictionary/persona variants
hold participation fixed, so their zero participation changes are
controls rather than evidence of invariance under full regeneration.
Renaming the baseline and reusing existing assignments produce zero changes
in all tracked fields, as expected for these controls.

\subsection{Validation Evidence and Workload Audit}
\label{app:validation}

\begin{table*}[!t]
\centering\footnotesize
\caption{Baseline validation audit. Online and eligible counts
are client--round pairs; selected records and drift-bearing records
are AAS totals over 50 rounds before local oversampling.}
\label{tab:validation-persona-audit}
\begin{tabular}{@{}lrrrrrr@{}}
\toprule
Persona & Clients & Records & Online pairs & Eligible pairs & Selected records & Selected drift rows\\
\midrule
Asian markets & 4 & 38 & 74 & 14 & 7 & 6 \\
Crypto & 5 & 69 & 113 & 28 & 16 & 11 \\
European & 8 & 36 & 147 & 15 & 10 & 10 \\
Institutional & 5 & 127 & 91 & 40 & 24 & 22 \\
Macro & 8 & 228 & 192 & 85 & 64 & 58 \\
Retail & 3 & 156 & 41 & 22 & 20 & 20 \\
Stock pickers & 2 & 426 & 44 & 44 & 147 & 135 \\
\midrule
Total & 35 & 1080 & 702 & 248 & 288 & 262 \\
\bottomrule
\end{tabular}
\end{table*}

\paragraph{Study scope.} This appendix describes the 35-client policy replay. The separate 100-client policy experiment appears in Section~\ref{sec:validation}. Their different tasks, outcomes, and first-completion times are evaluated separately.

We distinguish two complementary evidence sets. The construction audit
contains ten variants at workload seeds 42--44 on one source corpus;
it supplies the rates in Table~\ref{tab:measured-sensitivity}. The model
validation contains six controls and four policies, giving 24 runs at
training seed 42. 
We recompute the audits
below from workload records, availability matrices, selections, and
per-round metrics. The six validation controls share 1,080 record IDs,
identical record text, round assignment, and internal-code fields. There
are 972 drift-bearing records in this replay, compared with 907 in the
main experiment's workload (Table~\ref{tab:workload}). We
therefore report this as a supplemental validation, rather than pool
its metrics with the primary experiment or imply an exact rerun.

\paragraph{Construction interventions.}
In the three-seed workload audit, \emph{keywords modified} adds
\texttt{exchange traded fund} and \texttt{pension} to retail, adds
\texttt{bitcoin} and \texttt{ethereum} to crypto, and replaces the stock
keyword \texttt{pe} with \texttt{p/e} and \texttt{price to earnings}.
\emph{Personas added} introduces a GLOBAL fixed-income persona with
\texttt{bond}, \texttt{duration}, \texttt{coupon}, and
\texttt{credit spread}; \emph{personas removed} removes crypto.
\emph{Merged} combines institutional and stock personas into equity
analysis using their keyword union; \emph{split} replaces retail with
retirement savers (\texttt{retirement}, \texttt{401k}, \texttt{ira})
and fund investors (\texttt{etf}, \texttt{index fund}, \texttt{dividend}).
The region control swaps US/EU region metadata while retaining
timezones. The timezone control swaps US/ASIA timezone mappings while
retaining regions. Renaming applies a one-to-one persona relabeling;
reuse requests the modified dictionary but retains baseline assignments.
Participation is fixed for dictionary/persona changes, renaming, and
reuse; it is regenerated for the region/timezone controls. These
interventions explain what the earlier rate table measures.

\paragraph{Model-validation controls.}
The policy replay includes baseline, token-boundary matching,
the same merged/split persona definitions, timezone permutation, and
within-persona dispersion of drift-bearing records. The timezone
permutation reassigns complete stored availability traces across
clients, using the manifest's donor permutation; availability probabilities
and binary online status match donor traces exactly. It preserves the
total number of online client--rounds but changes their association
with client content. This differs from the timezone-mapping change in
the three-seed construction audit. The dispersed control moves whole
drift-bearing records within recipient personas while preserving text,
rounds, and code counts. It does not provide a separate concentrated
placement condition.

\paragraph{Training and paired comparisons.}
All 18 summaries report the same initial-model hash and
\texttt{distilgpt2}. Manifests specify 50 rounds, 35 clients, at most
three selected clients per round for budgeted policies, one local
epoch, batch size four, learning rate $5\times10^{-5}$, maximum sequence
length 256, and eightfold local drift oversampling. Files name the AAS
policy; we retain that correspondence in the tables.
\texttt{no\_groups} is the no-persona ablation. Its
implementation behavior can be compared, although exact removal of internal
score terms cannot be audited without the scheduler source.
Within every control, AAS and the no-persona policy select the same
number of clients in each round, and every selected client is
online and has current-round data. Their record and internal-exposure
counts differ because clients hold different amounts of data. The
\texttt{all\_available} reference instead selects every client with
records, bypassing both online status and the three-client budget. We
verify 341--432 offline selections across its six runs; it is an
unconstrained all-data reference, not a feasible availability-filtered
policy. Training data are shared within each control; selection and
subsequent model trajectories differ.

\paragraph{Persona Coverage and Matching Audit.}
\label{app:persona-audit}

Table~\ref{tab:validation-persona-audit} gives the baseline occupancy
and AAS selections. All seven personas have clients and records, but
coverage is highly uneven: two stock-picking clients hold 426 of
1,080 records (39.44\%), while eight European clients hold 36 (3.33\%).
The 702 online client--rounds yield only 248 eligible client--rounds.
Thus neither persona presence nor online status implies a balanced or
usable training opportunity. The assignment audit reports no
missing-persona fallbacks and every record's note persona matches its
recipient persona.

The original rule produces 207 unmatched records (19.17\%) and 293
positive-score ties (27.13\%). The lexical audit finds 585 occurrences
of \texttt{pe} by substring, all absent under boundary matching; these
touch 54.17\% of records.
The short strings \texttt{gm} and \texttt{defi} similarly have 8/8 and
5/5 substring-only matches. This demonstrates sensitivity to the
matching rule, not that every affected record has an incorrect persona:
other keywords, ties, and random fallback can preserve assignments.
The boundary control reduces positive ties to 26 (2.41\%) but increases
unmatched records to 487 (45.09\%). Removing accidental matches
therefore makes much more of this sparse dictionary's assignment rely
on fallback; it does not automatically create validated personas.

For fixed per-example NLLs $\ell_j$, define a group's weighted mean as
\[
L(G)=\frac{\sum_{j\in G}w_j\ell_j}{\sum_{j\in G}w_j},\qquad w_j>0.
\]
Merging nonempty groups gives a convex combination of their means;
therefore its mean lies between theirs. Exponentiation preserves that
ordering for group perplexity. Splitting a group can reveal a subset
with higher perplexity without changing the model. Thus changes in
worst-group perplexity can arise from partition changes alone. This
argument assumes the same examples and weighting rule; it does not
justify comparing different evaluation samples. The fixed partition
in the validation provides a common grouping alongside variant groups.

\end{document}

%% file: Figures/appendix_b_nll_trajectories.tex
\begin{tikzpicture}
\begin{groupplot}[group style={group size=2 by 1,horizontal sep=0.2cm},
width=.45\textwidth,height=4.2cm,xmin=0,xmax=49,ymin=5.05,ymax=6.1,
xlabel={Round},ylabel={Current-knowledge NLL},grid=major,grid style={gray!15},tick label style={font=\scriptsize},label style={font=\fontsize{8}{9}\selectfont},title style={font=\fontsize{8}{9}\selectfont}]
\nextgroupplot[title={Baseline}]
\addplot[color=blue!70!black,line width=1pt,solid] coordinates {(5,5.774191336198286) (6,5.815201976082542) (7,5.870401677631197) (8,5.833086235832622) (9,5.956560812268938) (10,5.923580809793919) (11,5.949145680278574) (12,5.916328020791105) (13,5.92155385017395) (14,5.862014841110125) (15,5.81210436458173) (16,5.78833502117413) (17,5.8014659528379084) (18,5.803023978256192) (19,5.7388863868365005) (20,5.740747907864775) (21,5.778575201012773) (22,5.7871689246450595) (23,5.723358841007628) (24,5.671490118488884) (25,5.603103919195688) (26,5.610085942806342) (27,5.610365255234919) (28,5.548700661934928) (29,5.5892691040625335) (30,5.5797761020680845) (31,5.513394516834583) (32,5.588577811822951) (33,5.469115427851424) (34,5.482688375988847) (35,5.381869680003116) (36,5.36890656010925) (37,5.3095652056793305) (38,5.311861896514893) (39,5.327758361760367) (40,5.295162888995388) (41,5.302591751515865) (42,5.2972387587815) (43,5.299932574128506) (44,5.295518798400817) (45,5.28967128095741) (46,5.244446570018552) (47,5.212372332320648) (48,5.188088890391576) (49,5.1977300839058875)};
\addplot[color=teal,line width=1pt,solid] coordinates {(5,5.774076851931485) (6,5.814922744577581) (7,5.870121569860549) (8,5.832987233102647) (9,5.9583126814705984) (10,5.913453841027413) (11,5.940268466518841) (12,5.907335952783694) (13,5.912425599067039) (14,5.853101465859554) (15,5.802796948992688) (16,5.779200245224711) (17,5.792849460198728) (18,5.793655183580187) (19,5.730092414437908) (20,5.732145317750086) (21,5.768791737077443) (22,5.777452795757173) (23,5.71692475924606) (24,5.665152318668562) (25,5.596185139317288) (26,5.607474601676321) (27,5.607279362122705) (28,5.547254130467613) (29,5.59059522923876) (30,5.581375578464291) (31,5.519089264415792) (32,5.5944634113671645) (33,5.477982414249655) (34,5.496542903612244) (35,5.396767464123275) (36,5.384122225029163) (37,5.331215699012347) (38,5.335546518682124) (39,5.353852954516256) (40,5.326920265168474) (41,5.336780365308126) (42,5.339510830347998) (43,5.34709888621853) (44,5.335579583212703) (45,5.339852265097501) (46,5.286153926289557) (47,5.255505716238011) (48,5.22524583114768) (49,5.224305202428091)};
\addplot[color=gray,line width=1pt,dashed] coordinates {(5,5.769961443814364) (6,5.806771408427846) (7,5.85320672534761) (8,5.80821293754952) (9,5.922494047437396) (10,5.878958518008499) (11,5.896061566699734) (12,5.857578455558669) (13,5.838139460756888) (14,5.774725539809207) (15,5.7116070996160095) (16,5.687585340831874) (17,5.68711005005182) (18,5.686315372358999) (19,5.621901714638488) (20,5.608512407288329) (21,5.633493498035762) (22,5.627099075566438) (23,5.595470193038644) (24,5.543732537870779) (25,5.446958607471944) (26,5.470468240925389) (27,5.46397323988698) (28,5.39804590182335) (29,5.448282753834959) (30,5.459902405099982) (31,5.3950750918080885) (32,5.4707773601484) (33,5.392741826436069) (34,5.407426349771847) (35,5.3276887896813845) (36,5.3218671406359395) (37,5.260850387918209) (38,5.29913534279708) (39,5.322622677461799) (40,5.296774375856969) (41,5.307675548891226) (42,5.303873912284248) (43,5.286774095631045) (44,5.311893306293215) (45,5.283390254787574) (46,5.207869107368357) (47,5.142428245293191) (48,5.162875259947227) (49,5.144750350920126)};
\nextgroupplot[title={Timezone permutation},ylabel={}]
\addplot[color=blue!70!black,line width=1pt,solid] coordinates {(5,5.772114320234819) (6,5.811531847173518) (7,5.866904281434559) (8,5.822544462418218) (9,5.944202793666294) (10,5.912702300426354) (11,5.932139307498388) (12,5.894941236041446) (13,5.89612475355726) (14,5.840702324087364) (15,5.791676810513372) (16,5.761132653120299) (17,5.75767023630911) (18,5.755876440887618) (19,5.692215339233886) (20,5.67853292676907) (21,5.699193243022378) (22,5.680865654099623) (23,5.619728976807545) (24,5.553802846638329) (25,5.42844705611039) (26,5.452168395376613) (27,5.445945630531857) (28,5.365506939510206) (29,5.405327840906675) (30,5.411103761719993) (31,5.342573831122876) (32,5.417927642038533) (33,5.354786779723603) (34,5.3656916708316444) (35,5.26616808562948) (36,5.275864927928948) (37,5.207170252293568) (38,5.2513808135147935) (39,5.2710065296289175) (40,5.2328136824724965) (41,5.241473700106144) (42,5.233223611848397) (43,5.194269578327195) (44,5.229103670100816) (45,5.181240992395611) (46,5.193243690006888) (47,5.109084738596342) (48,5.107879043875) (49,5.139776838288602)};
\addplot[color=teal,line width=1pt,solid] coordinates {(5,5.772541631351817) (6,5.812109752134844) (7,5.867440019335065) (8,5.822904875390273) (9,5.945550474984305) (10,5.914463338571131) (11,5.934084312673849) (12,5.896572784967599) (13,5.89775857634534) (14,5.842615331223994) (15,5.793634482570316) (16,5.764317078530721) (17,5.761102375641368) (18,5.760323976379594) (19,5.696561757832358) (20,5.683046362215857) (21,5.704137127149051) (22,5.68616225903649) (23,5.625496956750224) (24,5.559085034247052) (25,5.43367090851864) (26,5.4576778549414415) (27,5.450949024812819) (28,5.3697133472695855) (29,5.409680963051124) (30,5.415417234741734) (31,5.346402673906777) (32,5.423811487681711) (33,5.359760500063562) (34,5.370870301808451) (35,5.270662042132595) (36,5.279141787841704) (37,5.211600834137508) (38,5.256769414524456) (39,5.2753862654174615) (40,5.236038176636947) (41,5.243668265640736) (42,5.238632855708139) (43,5.198523873065805) (44,5.233172180696321) (45,5.187407048923795) (46,5.197343596372464) (47,5.1143243346858105) (48,5.112981468876453) (49,5.144736798337474)};
\addplot[color=gray,line width=1pt,dashed] coordinates {(5,5.769961487163197) (6,5.8067709532651035) (7,5.853206589108422) (8,5.80821269939094) (9,5.922493912833078) (10,5.878958668287604) (11,5.896061680879669) (12,5.857578455558669) (13,5.838139847732577) (14,5.774725562076091) (15,5.711607379498689) (16,5.687585456921921) (17,5.6871100027836485) (18,5.686315308988484) (19,5.62190196394376) (20,5.608512150968898) (21,5.633492881848932) (22,5.627099467828562) (23,5.595470052216725) (24,5.543732846786844) (25,5.446958391573395) (26,5.470468445720836) (27,5.4639728551993345) (28,5.398045860470234) (29,5.448282881349813) (30,5.459902102029847) (31,5.395075072773648) (32,5.470777411130989) (33,5.392741842128163) (34,5.407426314783796) (35,5.327688812686686) (36,5.32186672158251) (37,5.2608501071308185) (38,5.29913549894815) (39,5.322622449800826) (40,5.296774475720891) (41,5.307675205171108) (42,5.303874129266069) (43,5.286774153489946) (44,5.311893505380013) (45,5.283390255306439) (46,5.207869235824489) (47,5.142428675545819) (48,5.16287505551704) (49,5.144750192307976)};
\end{groupplot}\end{tikzpicture}

%% file: Figures/appendix_b_group_perplexity.tex
\begin{tikzpicture}
\begin{axis}[width=.94\linewidth,height=4.2cm,ybar,bar width=5pt,ymin=0,ymax=80,
ylabel={Worst-persona perplexity},xtick={0,1,2,3,4,5},
xticklabels={Baseline,Merged,Split,Timezone,Dispersed},
x tick label style={font=\scriptsize,rotate=30,anchor=east},enlarge x limits=.13,
legend style={font=\scriptsize,at={(.98,.98)},anchor=north east,draw=none},tick label style={font=\scriptsize},label style={font=\fontsize{8}{9}\selectfont}]
\addplot[fill=orange!85!black,draw=orange!85!black] coordinates {(0,38.588224456708694) (1,40.26866304045155) (2,43.64315762298907) (3,38.06909201277539) (4,39.4972714007732)};
\addlegendentry{Variant partition}
\addplot[fill=blue!70!black,draw=blue!70!black] coordinates 
{(0,38.588224456708694) (1,40.99057178824228) (2,40.15927188486934) (3,38.06909201277539) (4,39.4972714007732)};
\addlegendentry{Fixed partition}
\end{axis}\end{tikzpicture}

%% file: Figures/appendix_b_selected_exposures.tex
\begin{tikzpicture}
\begin{axis}[width=.96\linewidth,height=4.2cm,ybar,bar width=5pt,
ymin=0,ymax=310,ylabel={Selected drift-bearing text records},
xtick={0,1,2,3,4,5},xticklabels={Baseline,Merged,Split,Timezone,Dispersed},
x tick label style={font=\scriptsize,rotate=30,anchor=east},enlarge x limits=.13,
legend style={font=\scriptsize,at={(.5,1.03)},anchor=south,legend columns=2,draw=none},tick label style={font=\scriptsize},label style={font=\fontsize{8}{9}\selectfont},title style={font=\fontsize{8}{9}\selectfont}]
\addplot[fill=blue!70!black,draw=blue!70!black] coordinates {(0,262.0) (1,258.0) (2,215.0) (3,236.0) (4,238.0)};
\addlegendentry{AAS}
\addplot[fill=teal,draw=teal] coordinates {(0,268.0) (1,262.0) (2,217.0) (3,237.0) (4,243.0)};
\addlegendentry{No persona scoring}
\end{axis}\end{tikzpicture}

%% file: Figures/full_persona_sensitivity_table.tex
\begin{table*}[t]
\centering
\scriptsize
\setlength{\tabcolsep}{3.5pt}
\caption{Workload sensitivity across seeds 42--44. All entries are
percentages. Unmatched and positive-tie rates are identical across the
three seeds; change rates show mean [minimum, maximum]. Changes are
relative to each seed's baseline. Every run reports zero empty personas
and zero recipient-persona mismatches.}
\label{tab:measured-sensitivity}
\begin{tabular}{@{}lrrrrrrrr@{}}
\toprule
Variant & Unmatched & Pos. tie & Note persona & Client & Region & Timezone & Avail. prob. & Online status\\
\midrule
Baseline & 19.17 & 27.13 & 0 & 0 & 0 & 0 & 0 & 0 \\
Keywords modified & 41.48 & 8.61 & 52.78 [52.50, 53.33] & 97.72 [97.59, 97.78] & 0 & 0 & 0 & 0 \\
Personas added & 15.74 & 33.43 & 36.20 [35.46, 36.57] & 98.09 [97.87, 98.24] & 0 & 0 & 0 & 0 \\
Personas removed & 22.13 & 25.65 & 31.45 [30.28, 32.22] & 96.64 [93.89, 98.43] & 0 & 0 & 0 & 0 \\
Personas merged & 19.17 & 18.98 & 67.47 [66.76, 67.87] & 97.59 [96.76, 98.24] & 0 & 0 & 0 & 0 \\
Personas split & 19.17 & 27.13 & 39.57 [38.80, 40.09] & 96.45 [93.52, 98.15] & 0 & 0 & 0 & 0 \\
Region changed & 19.17 & 27.13 & 0 & 0 & 56.19 [48.57, 68.57] & 0 & 0 & 0 \\
Timezone changed & 19.17 & 27.13 & 0 & 0 & 0 & 49.52 [40.00, 65.71] & 35.66 [28.80, 47.31] & 12.38 [9.94, 16.63] \\
Renamed & 19.17 & 27.13 & 0 & 0 & 0 & 0 & 0 & 0 \\
Reuse existing & 19.17 & 27.13 & 0 & 0 & 0 & 0 & 0 & 0 \\
\bottomrule
\end{tabular}
\end{table*}